\documentclass[10pt]{article}
\pdfmapfile{+lm.map}
\pdfmapfile{+symbols.map}

\usepackage[accepted]{tmlr}

\usepackage{amsmath}
\usepackage{amssymb}
\usepackage{amsthm}
\usepackage{mathtools}
\usepackage{float}
\usepackage{booktabs} 

\usepackage{graphicx}
\usepackage{xcolor}
\usepackage{tikz}
\usetikzlibrary{
    arrows.meta,
    positioning,
    calc,
    decorations.pathreplacing
}

\usepackage{pgfplots}
\pgfplotsset{compat=1.18}

\usepackage{hyperref}
\hypersetup{hidelinks}
\usepackage[capitalize,noabbrev]{cleveref}
\usepackage{enumitem}

\theoremstyle{plain}
\newtheorem{theorem}{Theorem}[section]

\newtheorem{corollary}[theorem]{Corollary}

\theoremstyle{definition}

\newtheorem{assumption}[theorem]{Assumption}

\theoremstyle{remark}

\providecommand{\R}{\mathbb{R}}

\providecommand{\one}{\mathbf{1}}

\providecommand{\Tclass}{\mathcal{T}}
\providecommand{\Leaves}{\mathcal{L}}
\providecommand{\Splits}{\mathcal{S}}

\providecommand{\Mcone}{\mathcal{M}}

\title{Learning One Decision Tree Across Survival Prediction \\ Horizons}

\author{%
  \name Pedro Chumpitaz-Flores \email{pedro.chumpitaz@outlook.com} \\
  \addr Pontificia Universidad Cat\'olica del Per\'u, Lima, Peru
  \AND
  \name Oscar Miranda \email{miranda.oe@pucp.pe} \\
  \addr Pontificia Universidad Cat\'olica del Per\'u, Lima, Peru
}

\def\month{11}
\def\year{2026}
\def\openreview{\url{https://openreview.net/forum?id=DVjZJaWXL1}\\[2pt]
{\bf Code:} \url{https://github.com/PedroChumpitaz/Multi-Horizon-Survival-Trees}}

\begin{document}

\maketitle

\begin{abstract}

Survival predictions are often reported at several future times, raising a practical question: can separate decision trees fitted at each prediction horizon be replaced by one small tree that uses the same subgroup definitions across horizons without substantially reducing predictive accuracy? We compare horizon-specific trees with a common-partition tree {\color{black}at matched per-tree size}. The common tree minimizes a censoring-adjusted Brier loss and assigns each leaf a nonincreasing survival profile. Across ten right-censored datasets, held-out prediction differences are small on most datasets. {\color{black}The difference in minimum training loss between horizon-specific and common-partition trees varies across datasets}, while imposing monotonicity adds negligible loss. Simulations further show that the predictive effect of requiring a common partition is not determined solely by whether the underlying partition changes over time. A mortgage termination application illustrates the resulting representation: one tree with a survival profile for each subgroup.

\end{abstract}

\section{Introduction}
\label{intro}

When survival predictions are reported at multiple prediction horizons,
fitting a separate decision tree at each horizon allows the partition to
change over time. The same individual may therefore be assigned using
different rules at different prediction times, so the resulting subgroups
need not have the same definition across horizons. A single tree avoids
this problem by using one common partition at every prediction horizon.
The survival probabilities associated with each leaf should also be
nonincreasing over time so that they form a valid survival profile. These
are distinct requirements: the common partition determines whether the
subgroup definitions remain fixed across horizons, whereas monotonicity
concerns the predictions attached to each subgroup. This distinction
leads to three questions. First, {\color{black}how does the predictive
performance of one common tree compare with separately fitted
horizon-specific trees?} Second, {\color{black}how do their minimum
training losses compare, and what is the additional loss from imposing
monotonicity?} Third, how much do subgroup definitions vary across
horizon-specific trees when monotonicity is corrected post hoc?
We answer these questions by comparing horizon-specific and
common-partition trees {\color{black}at matched per-tree size and
evaluating their predictive performance on held-out data}.

\begin{figure}[h]

\centering

\begin{tikzpicture}[
    scale=0.86,
    transform shape,
    decision/.style={
        draw,
        rounded corners=4pt,
        minimum width=2.6cm,
        minimum height=0.82cm,
        align=center,
        fill=gray!10,
        font=\small
    },
    borrower/.style={
        draw=blue!70!black,
        rounded corners=4pt,
        minimum width=2.5cm,
        minimum height=0.82cm,
        align=center,
        fill=blue!7,
        line width=0.9pt,
        font=\small
    },
    other/.style={
        draw,
        rounded corners=4pt,
        minimum width=2.2cm,
        minimum height=0.78cm,
        align=center,
        fill=gray!7,
        font=\small
    },
    warning/.style={
        draw=red!70!black,
        rounded corners=4pt,
        minimum width=7.0cm,
        minimum height=1.05cm,
        align=center,
        fill=red!5,
        line width=0.9pt,
        font=\small
    },
    valid/.style={
        draw=blue!70!black,
        rounded corners=4pt,
        minimum width=5.0cm,
        minimum height=1.05cm,
        align=center,
        fill=blue!5,
        line width=0.9pt,
        font=\small
    },
    edge/.style={
        line width=0.7pt
    },
    borroweredge/.style={
        draw=blue!70!black,
        line width=1.0pt
    },
    lab/.style={
        font=\scriptsize
    },
    title/.style={
        font=\small\bfseries
    }
]

\node[title] at (0,1.10)
{(a) Separate horizon-specific trees};

\node[font=\small\bfseries] at (-4.8,0.35)
{12 months};

\node[decision] (r12) at (-4.8,-0.45)
{UPB \(\leq \$450{,}000\)?};

\node[borrower] (p12) at (-4.8,-1.75)
{Mortgage leaf\\
\(1-S(12)=8\%\)};

\draw[borroweredge]
(r12.south)
-- node[lab, right] {Yes}
(p12.north);

\node[font=\small\bfseries] at (0,0.35)
{24 months};

\node[decision] (r24) at (0,-0.45)
{Rate \(\leq 4.0\%\)?};

\node[borrower] (p24) at (0,-1.75)
{Mortgage leaf\\
\(1-S(24)=6\%\)};

\draw[borroweredge]
(r24.south)
-- node[lab, right] {Yes}
(p24.north);

\node[font=\small\bfseries] at (4.8,0.35)
{36 months};

\node[decision] (r36) at (4.8,-0.45)
{UPB \(\leq \$430{,}000\)?};

\node[borrower] (p36) at (4.8,-1.75)
{Mortgage leaf\\
\(1-S(36)=17\%\)};

\draw[borroweredge]
(r36.south)
-- node[lab, right] {Yes}
(p36.north);

\node[warning] at (0,-3.05)
{Different rules define the mortgage subgroup across horizons\\
\(8\%>6\%\) also violates monotonicity};

\draw[
    gray!50,
    densely dotted,
    line width=0.7pt
]
(-6.5,-3.85) -- (6.5,-3.85);

\node[title] at (0,-4.40)
{(b) One tree across prediction horizons};

\node[decision] (root) at (0,-5.40)
{UPB \(\leq \$450{,}000\)?};

\node[decision] (rate) at (-2.4,-6.80)
{Rate \(\leq 4.0\%\)?};

\node[other] (rootother) at (2.4,-6.80)
{Other mortgages};

\draw[borroweredge]
(root.south)
-- (0,-6.05)
-- node[lab, above left] {Yes}
(rate.north);

\draw[edge]
(root.south)
-- (0,-6.05)
-- node[lab, above right] {No}
(rootother.north);

\node[
    borrower,
    minimum width=4.7cm
] (target) at (-6.5,-8.40)
{Mortgage leaf\\
\(1-S(12)=7\%,\quad
  1-S(24)=11\%,\quad
  1-S(36)=16\%\)};

\node[other] (rateother) at (-0.6,-8.40)
{Other mortgages};

\draw[borroweredge]
(rate.south)
-- (-2.4,-7.50)
-- node[lab, above left] {Yes}
(target.north);

\draw[edge]
(rate.south)
-- (-2.4,-7.50)
-- node[lab, above right] {No}
(rateother.north);

\node[valid] at (4.5,-8.40)
{Same subgroup definition at every horizon\\
\(7\%\leq 11\%\leq 16\%\)};

\end{tikzpicture}

\caption{Illustrative mortgage termination example with multiple
prediction horizons. Separate horizon-specific trees can use different
rules for the same mortgage at different prediction times, so subgroup
definitions vary across horizons; their predictions may also violate
monotonicity. A common tree uses the same decision path at every horizon
and attaches a valid cumulative termination profile to each leaf.
Numerical values and split thresholds are illustrative.}

\label{fig:mortgage_multihorizon_example}

\end{figure}
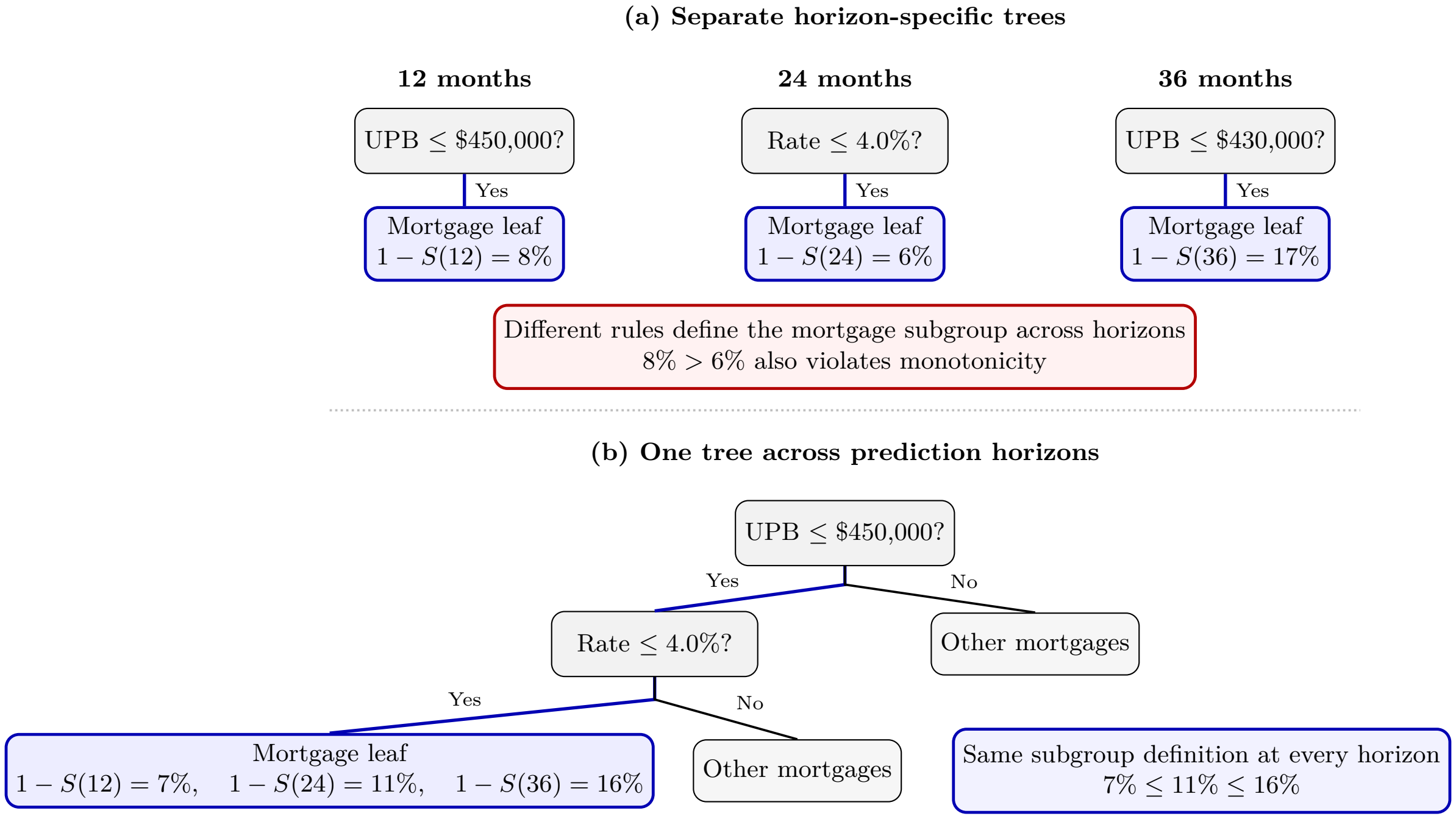

Consider mortgage termination prediction as an example. Suppose a
mortgage has an original unpaid principal balance of
\(\$420{,}000\) and an original interest rate of \(3.9\%\), and
cumulative termination probabilities are required at 12, 24, and 36
months. As illustrated in
Figure~\ref{fig:mortgage_multihorizon_example}, separately fitted trees
may use different rules at the three horizons, so the subgroup definition
used for the same mortgage changes with prediction time. They may also
return cumulative termination probabilities such as \(8\%\), \(6\%\),
and \(17\%\), which are invalid because cumulative termination
probability should be nondecreasing. A common tree instead uses the same
decision path at every horizon and attaches a cumulative termination
profile to the resulting leaf, for example probabilities of
\(7\%\), \(11\%\), and \(16\%\).

We learn survival probabilities directly at the selected prediction
horizons using a Brier loss adjusted for right censoring
\citep{graf1999assessment,gerds2006}. For a fixed leaf, the optimal
nonincreasing survival vector is obtained by weighted isotonic regression
\citep{barlow1972,robertson1988}. The resulting leaf losses are additive
across leaves, allowing the minimum-loss tree to be found among the
candidate trees. At the population level, under conditional independent
censoring and positivity, the censoring-adjusted loss is minimized by
the conditional survival probabilities at the selected horizons. Since
these probabilities are already nonincreasing, imposing monotonicity
does not change the population target. Thus, requiring a common
partition and imposing monotonicity address different parts of the
problem: the former restricts the subgroup definitions across
prediction horizons, while the latter constrains the survival
probabilities within each subgroup.

The main contributions are as follows.

\begin{enumerate}[leftmargin=2em]

    \item {\color{black}
    The main contribution is an empirical comparison between
    horizon-specific trees and a common-partition tree across multiple
    prediction horizons. We compare minimum training loss at matched
    per-tree size and held-out predictive performance.
    }

    \item {\color{black}
    We compare the common-partition tree with and without monotonicity
    to quantify the additional training loss from imposing monotone
    survival probabilities.
    }
    For a fixed leaf, the optimal survival profile is obtained by
    weighted isotonic regression. Under the stated censoring assumptions,
    imposing monotonicity preserves the population survival target.

    \item We quantify how subgroup definitions vary across
    horizon-specific trees when monotonicity is corrected post hoc. We
    study these comparisons using real survival datasets, simulations
    with known survival mechanisms, and a mortgage termination application.

\end{enumerate}

Section~\ref{related} positions the formulation relative to the closest
survival-tree and multiple-output tree methods. Section~2 presents the
learning objective and algorithm, Section~3 studies the population target
of the loss, and Section~4 evaluates the common-partition requirement and
presents the mortgage termination application.

\subsection{Related Work}
\label{related}

\paragraph{Survival trees.}

Survival trees have been constructed using several splitting and
prediction criteria
\citep{gordon1985tree,segal1988regression,molinaro2004tree}. More recent
work has developed methods for fitting survival trees by searching over
tree structures. Optimal Survival Trees uses local search
\citep{bertsimas2022optimal}. SurTree uses dynamic programming with a
proportional hazards likelihood
\citep{huisman2024optimal}. Optimal Sparse Survival Trees (OSST) also
uses dynamic programming, estimates a Kaplan--Meier survival function
within each leaf, and optimizes a regularized integrated Brier score
\citep{zhang2024optimal}. These methods fit a single survival tree,
whereas our question is how predictive performance changes when one
common partition is required instead of allowing a different tree at
each prediction horizon.

\paragraph{Multiple outputs and common model structure.}

Regression trees have also been extended to multivariate and
multi-target outcomes, using one partition to predict multiple responses
\citep{death2002multivariate,kocev2009multitarget}. In survival analysis,
\citet{roy2022survival} formulate time-to-event prediction as a
semi-supervised multi-target regression problem and fit predictive
clustering trees and ensembles. Our question is different: we compare
horizon-specific trees with a common-partition tree
{\color{black}at matched per-tree size, examining differences in minimum
training loss and held-out predictive performance}. In our setting,
the predictions are survival probabilities at ordered horizons,
right censoring is handled through a censoring-adjusted loss,
and {\color{black}the proposed common tree assigns a nonincreasing
survival profile to each leaf}.

\paragraph{Censoring-adjusted prediction and monotonicity.}

For right-censored outcomes, inverse probability of censoring weighting
can be used to evaluate Brier loss at a prediction horizon
\citep{graf1999assessment}, and losses across horizons can be combined to
evaluate survival prediction over time \citep{gerds2006}. Their
population interpretation depends on the censoring assumptions and the
weights used \citep{gerds2006,rindt2022}. We use this censoring-adjusted
loss to estimate survival probabilities directly at the selected
horizons. {\color{black}In our proposed method, we use weighted isotonic
regression to estimate survival probabilities within each leaf,
constraining them to be nonincreasing across prediction horizons}
\citep{barlow1972,robertson1988}.
\section{Method}
\label{sec:method}

The method estimates survival probabilities at a finite set of ordered
prediction times using one common tree partition. Each leaf contains a
nonincreasing vector of survival probabilities. Proofs of the results in this section are
provided in Appendix~\ref{app:proofs}.

\subsection{Learning problem}
\label{sec:problem-formulation}

{\color{black}
Let \(X\in\R^p\) denote the predictor vector, \(T\) the event time,
and \(C\) the censoring time.
}
The observed data are
\[
    \mathcal D_n
    =
    \left\{
        (x_i,\widetilde T_i,\Delta_i)
    \right\}_{i=1}^n,
\]
where {\color{black}\(x_i\) is the observed predictor vector},
\(\widetilde T_i=\min(T_i,C_i)\) is the observed time, and
\(\Delta_i=\one\{T_i\le C_i\}\) indicates whether the event was
observed. Let
\[
    0<\tau_1<\cdots<\tau_K
\]
be the prediction times and define
\[
    Z_{ik}
    =
    \one\{\widetilde T_i>\tau_k\}.
\]
If an individual is censored before \(\tau_k\), the survival status at
that prediction time is unknown, so the Brier loss is adjusted using
inverse probability of censoring weighting
\citep{graf1999assessment,gerds2006}.

For a covariate value \(x\), define
\[
    G_{>}(\tau\mid x)
    =
    \mathbb P(C>\tau\mid X=x),
    \qquad
    G_{\ge}(t\mid x)
    =
    \mathbb P(C\ge t\mid X=x).
\]

{\color{black}
Their estimators are denoted by
\(\widehat G_{>}(t\mid x)\) and
\(\widehat G_{\ge}(t\mid x)\), respectively.

In the benchmark, censoring survival is estimated using a marginal
Kaplan--Meier estimator with \(1-\Delta_i\) as the censoring-event
indicator. Let \(I_{\mathrm{fit}}\) denote the sample used to estimate
the censoring distribution. Define
\[
    r(u)
    =
    \sum_{i\in I_{\mathrm{fit}}}
    \one\{\widetilde T_i\ge u\},
    \qquad
    d(u)
    =
    \sum_{i\in I_{\mathrm{fit}}}
    \one\{\widetilde T_i=u,\Delta_i=0\}.
\]
The estimators are
\[
    \widehat G_{>}(t)
    =
    \prod_{u\le t}
    \left(1-\frac{d(u)}{r(u)}\right),
    \qquad
    \widehat G_{\ge}(t)
    =
    \prod_{u<t}
    \left(1-\frac{d(u)}{r(u)}\right),
\]
where the products are over observed censoring times.
These marginal estimates do not depend on \(x\), so
\[
    \widehat G_{>}(t\mid x)
    =
    \widehat G_{>}(t),
    \qquad
    \widehat G_{\ge}(t\mid x)
    =
    \widehat G_{\ge}(t).
\]
Their use to estimate the conditional probabilities requires the
censoring distribution to be independent of \(X\).

The censoring estimator is fitted on the training sample for model
selection and validation, then refitted on the combined training and
validation sample for final fitting and test evaluation.
Test observations are excluded from its estimation.
}

The empirical weight for observation \(i\) at prediction time
\(\tau_k\) is
\begin{equation}
\begin{aligned}
    w_{ik}
    ={}&
    \frac{
        \one\{\widetilde T_i>\tau_k\}
    }{
        \widehat G_{>}(\tau_k\mid x_i)
    }\\
    &+
    \frac{
        \one\{
            \widetilde T_i\le\tau_k,
            \Delta_i=1
        \}
    }{
        \widehat G_{\ge}(\widetilde T_i\mid x_i)
    }.
    \label{eq:ipcw-weight}
\end{aligned}
\end{equation}
An individual censored before \(\tau_k\) receives weight zero at that
prediction time. For the finite-sample comparisons below, the estimated
weights are treated as fixed nonnegative quantities. Let
\(\alpha_k>0\), \(k=1,\ldots,K\), be fixed weights assigned to the
prediction times, for example from a trapezoidal approximation to an
integrated Brier score.

For feature \(f\), let \(\mathcal B_f\) be a finite set of candidate
thresholds. A candidate split has the form
\[
    x_f\le b,
    \qquad
    b\in\mathcal B_f.
\]
{\color{black}
For a nonempty observation set \(A\subseteq\{1,\ldots,n\}\)
and an ordered set of prediction horizons
\(H\subseteq\{1,\ldots,K\}\), let \(\Tclass_{h,H}(A)\)
denote the finite class of binary decision trees of depth at most
\(h\) that can be constructed from the candidate splits.
Candidate splits and minimum leaf counts are determined using
observations with positive IPCW weight at one or more horizons
in \(H\). For \(t\in\Tclass_{h,H}(A)\), let \(m(t)\)
be its number of splits, \(\Leaves(t)\) its leaves, and
\(A_\ell\) the observations assigned to leaf \(\ell\).
}

{\color{black}Define}
\[
    \Mcone_H
    =
    \left\{
        (s_k)_{k\in H}\in[0,1]^{|H|}:
        s_k\ge s_{k'}
        \text{ whenever }
        k<k',
        \quad
        k,k'\in H
    \right\}.
\]
For a leaf containing observations \(B\), define
\begin{equation}
    c_H(B)
    =
    \min_{s\in\Mcone_H}
    \sum_{i\in B}
    \sum_{k\in H}
    \alpha_k w_{ik}(Z_{ik}-s_k)^2.
    \label{eq:leaf-objective}
\end{equation}
{\color{black}
The corresponding tree loss is
\[
    C_H(t)
    =
    \sum_{\ell\in\Leaves(t)}
    c_H(A_\ell),
\]
}
and the full prediction grid is denoted by
\[
    F=\{1,\ldots,K\}.
\]

{\color{black}
The proposed method jointly estimates the tree and the survival
probabilities within its leaves. For a fitting sample \(A\) and
prediction horizons \(H\), the optimization problem is
\begin{subequations}
\label{eq:joint-tree-problem}
\begin{align}
\min_{t,\{s_\ell\}}
\quad &
\sum_{\ell\in\Leaves(t)}
\sum_{i\in A_\ell}
\sum_{k\in H}
\alpha_k w_{ik}(Z_{ik}-s_{\ell,k})^2
+\lambda m(t)
\\
\text{subject to}\quad
& t\in\Tclass_{h,H}(A),
\\
& s_\ell\in\Mcone_H,
\qquad \ell\in\Leaves(t).
\end{align}
\end{subequations}
Here, \(s_\ell=(s_{\ell,k})_{k\in H}\) is the vector
of survival probabilities assigned to leaf \(\ell\), and
\(\lambda\ge0\) controls the number of splits. Proposed uses
\(H=F\).

For comparisons at a fixed tree size \(m\), the constraint
\(m(t)=m\) is imposed and the penalty is omitted. Given a tree,
weighted isotonic regression determines the optimal survival
probabilities within each leaf. Dynamic programming then finds
the tree with minimum loss.
}

\subsection{Prediction within a leaf}
\label{sec:leaf-prediction}

For a fixed leaf \(B\) and prediction time \(k\), define
\[
    W_{B,k}
    =
    \sum_{i\in B}w_{ik},
    \qquad
    R_{B,k}
    =
    \sum_{i\in B}w_{ik}Z_{ik}.
\]
The quadratic leaf loss depends on the observations through these
quantities, which are additive over disjoint observation sets.

\begin{theorem}[Optimal leaf prediction]
\label{thm:optimal-leaf}

Let \(H\subseteq\{1,\ldots,K\}\) be ordered and \(B\) be a nonempty
leaf. For every \(k\in H\) with \(W_{B,k}>0\), define
\[
    y_{B,k}
    =
    \frac{R_{B,k}}{W_{B,k}},
    \qquad
    \beta_{B,k}
    =
    \alpha_kW_{B,k}.
\]
The minimizers of \eqref{eq:leaf-objective} are obtained by solving
\begin{equation}
    \min_{s\in\Mcone_H}
    \sum_{\substack{
        k\in H:\\
        W_{B,k}>0
    }}
    \beta_{B,k}(s_k-y_{B,k})^2.
    \label{eq:isotonic-leaf-problem}
\end{equation}
Thus, the optimal survival probabilities in a leaf are obtained by
weighted isotonic regression.
\end{theorem}

For positive-weight coordinates, \(y_{B,k}\) is the weighted proportion
of observations in the leaf that remain event-free beyond \(\tau_k\).
Problem~\eqref{eq:isotonic-leaf-problem} can be solved by the
pool-adjacent-violators algorithm
\citep{barlow1972,robertson1988}. Coordinates with \(W_{B,k}=0\)
contribute no loss and may be omitted while fitting. After omitting
these coordinates, let \(\mathcal P_H(B)\) be the consecutive blocks
returned by the algorithm. For \(D\in\mathcal P_H(B)\), the fitted
survival probability is
\begin{equation}
    \overline s_D
    =
    \frac{
        \sum_{k\in D}\alpha_kR_{B,k}
    }{
        \sum_{k\in D}\alpha_kW_{B,k}
    }.
    \label{eq:pava-group-mean}
\end{equation}

\begin{corollary}[Minimum leaf loss]
\label{cor:leaf-cost}

For every ordered set \(H\), the minimum loss in leaf \(B\) is
\begin{equation}
    c_H(B)
    =
    \sum_{k\in H}\alpha_kR_{B,k}
    -
    \sum_{D\in\mathcal P_H(B)}
    \frac{
        \left(
            \sum_{k\in D}\alpha_kR_{B,k}
        \right)^2
    }{
        \sum_{k\in D}\alpha_kW_{B,k}
    }.
    \label{eq:minimum-leaf-loss}
\end{equation}
Only blocks with positive total weight are included in the second sum.
\end{corollary}

\subsection{Learning the tree by dynamic programming}
\label{sec:exact-tree-optimization}

{\color{black}
Define the minimum training loss among trees with exactly \(m\) splits:
}
\begin{equation}
    G_{A,h,H}(m)
    =
    \min_{\substack{
        {\color{black}t\in\Tclass_{h,H}(A)}\\
        {\color{black}m(t)}=m
    }}
    C_H({\color{black}t}).
    \label{eq:fixed-size-value}
\end{equation}
Set \(G_{A,h,H}(m)=+\infty\) when no tree with exactly \(m\) splits is
feasible. Let {\color{black}\(\Splits_H(A)\)} be the candidate splits
available at \(A\) {\color{black}for the horizons in \(H\)}, and for
\(b\in{\color{black}\Splits_H(A)}\), let \(A_b^-\) and \(A_b^+\)
be its two child subsets.

\begin{theorem}[Dynamic programming recursion]
\label{thm:tree-recursion}

For every \(h\ge0\),
{\color{black}
\[
    G_{A,h,H}(0)
    =
    \begin{cases}
        c_H(A), & \text{if the single-leaf tree is feasible},\\
        +\infty, & \text{otherwise}.
    \end{cases}
\]
}
For \(h=0\) and \(m\ge1\),
\[
    G_{A,0,H}(m)
    =
    +\infty.
\]
For \(h\ge1\) and \(m\ge1\),
\begin{equation}
\begin{aligned}
    G_{A,h,H}(m)
    =
    \min_{b\in{\color{black}\Splits_H(A)}}
    \min_{\substack{
        m_L,m_R\ge0\\
        m_L+m_R=m-1
    }}
    \bigl\{
        &G_{A_b^-,h-1,H}(m_L)\\
        &+
        G_{A_b^+,h-1,H}(m_R)
    \bigr\}.
    \label{eq:dp-recursion}
\end{aligned}
\end{equation}
\end{theorem}

The recursion follows from the additivity of the leaf loss: for a fixed
root split, the left and right subtrees can be optimized separately.

{\color{black} \paragraph{Computational complexity.}
Let \(B{\color{black}\ge1}\) {\color{black}bound} the number of candidate splits
in \(\Splits_H(A')\) over the subsets considered, and
let \(M\) be the maximum number of splits per tree.
For a tree with \(m\) splits, \eqref{eq:dp-recursion}
examines at most \(Bm\) combinations of a root split
and the sizes of its two subtrees. {\color{black}Reusing the values for
each subset and remaining depth across tree sizes, computing} all tree
sizes up to \(M\) therefore requires \(O(BM^2)\)
comparisons for each subset and remaining depth.
With maximum depth \(h\), the number of such
subproblems is \(O((2B)^h)\), giving a worst-case
bound of \(O(BM^2(2B)^h)\) comparisons.
Computing the leaf costs \(c_H(A')\) adds to this cost.}

For model selection, tree size is controlled by a penalty on the number
of splits:
\begin{equation}
    \min_{{\color{black}t\in\Tclass_{h,H}(A)}}
    \left\{
        C_H({\color{black}t})+\lambda m({\color{black}t})
    \right\},
    \qquad
    \lambda\ge0.
    \label{eq:penalized-tree-problem}
\end{equation}
{\color{black}
The parameter \(\lambda\) is selected using validation IBS for
the models evaluated on held-out data.
}

\section{Statistical properties}
\label{sec:statistical-properties}

{\color{black}
The empirical learning problem above requires only fixed nonnegative
empirical weights.
} We now characterize the population target of the
censoring-adjusted loss when the true conditional censoring distribution
is used. The analysis assumes conditional independent censoring and
positivity. Proofs are provided in Appendix~\ref{app:proofs}.

\begin{assumption}[Conditional independent censoring]
\label{ass:conditional-censoring}
\[
    T\perp C\mid X.
\]
\end{assumption}

\begin{assumption}[Positivity]
\label{ass:positivity}

For every prediction time \(\tau_k\),
\[
    G_{>}(\tau_k\mid X)>0
\]
whenever
\[
    \mathbb P(T>\tau_k\mid X)>0.
\]
In addition,
\[
    G_{\ge}(T\mid X)>0
\]
almost surely on
\[
    \{T\le\tau_K\}.
\]
\end{assumption}

For a measurable prediction \(s_k(X)\in[0,1]\), define the population
censoring-adjusted loss at prediction time \(\tau_k\) by
\begin{equation}
\begin{aligned}
\ell_k(s_k)
={}&
\frac{
    \one\{\widetilde T>\tau_k\}
}{
    G_{>}(\tau_k\mid X)
}
\left(
    1-s_k(X)
\right)^2\\
&+
\frac{
    \one\{
        \widetilde T\le\tau_k,
        \Delta=1
    \}
}{
    G_{\ge}(\widetilde T\mid X)
}
s_k(X)^2.
\label{eq:population-loss}
\end{aligned}
\end{equation}
Each contribution in \eqref{eq:population-loss} is defined to be zero
whenever its indicator is zero.
Let
\[
    S_k(X)
    =
    \mathbb P(T>\tau_k\mid X).
\]

\begin{theorem}[Population target at one prediction time]
\label{thm:population-one-time}

Under Assumptions~\ref{ass:conditional-censoring}
and~\ref{ass:positivity},
\begin{equation}
    \mathbb E[\ell_k(s_k)\mid X]
    =
    \mathbb E
    \left[
        \left(
            \one\{T>\tau_k\}
            -
            s_k(X)
        \right)^2
        \,\middle|\,
        X
    \right].
    \label{eq:population-identity}
\end{equation}
Equivalently,
\begin{equation}
\begin{aligned}
    \mathbb E[\ell_k(s_k)\mid X]
    =
    S_k(X)\left(1-S_k(X)\right)
    +
    \left(s_k(X)-S_k(X)\right)^2.
    \label{eq:population-risk-decomposition}
\end{aligned}
\end{equation}
The unique minimizer is therefore
\begin{equation}
    s_k^\star(X)
    =
    S_k(X)
    =
    \mathbb P(T>\tau_k\mid X).
    \label{eq:population-target}
\end{equation}
\end{theorem}

Because
\[
    \tau_1<\cdots<\tau_K,
\]
the conditional survival probabilities satisfy
\[
    S_1(X)\ge\cdots\ge S_K(X).
\]
Thus, the population target already satisfies the monotonicity
constraint.

\begin{corollary}[Population target within a fixed partition]
\label{cor:population-partition}

Under Assumptions~\ref{ass:conditional-censoring}
and~\ref{ass:positivity}, let
\(\{B_1,\ldots,B_J\}\) be a finite measurable partition of the
predictor space with
\[
    \mathbb P(X\in B_j)>0,
    \qquad
    j=1,\ldots,J.
\]
Among prediction vectors that are constant within \(B_j\), the
population minimizer is
\begin{equation}
    s_{B_j,k}^\star
    =
    \mathbb P(T>\tau_k\mid X\in B_j),
    \qquad
    k=1,\ldots,K.
    \label{eq:leaf-population-target}
\end{equation}
This vector is nonincreasing in \(k\). Hence, for any fixed partition,
the minimum population risk over unrestricted leaf survival vectors is
equal to the minimum over nonincreasing leaf survival vectors.
Consequently, if the same class of tree partitions is used with and
without the monotonicity constraint, imposing monotonicity does not
change the minimum population risk over that class.
\end{corollary}

These results use the true conditional censoring distribution. In the
empirical evaluation, censoring is estimated using a marginal
Kaplan--Meier estimator. When censoring depends on the predictors,
marginal weighting need not recover the conditional survival target
\citep{gerds2006,rindt2022}, and conditional censoring weights may be
required.

\clearpage

\section{Experiments}
\label{sec:empirical-evaluation}

The experiments address three questions: {\color{black}the predictive
performance of horizon-specific and common trees}, the additional
effect of imposing monotonicity, and how much subgroup definitions
vary across horizon-specific trees when monotonicity is corrected
post hoc.

\subsection{Experimental setup}
\label{sec:experimental-setup}

We use ten right-censored datasets and five prespecified,
event-stratified 60/20/20 training, validation, and test splits. Eight
prediction horizons are chosen from training-sample event-time
quantiles and held fixed during validation and testing. Hyperparameters
are selected by validation integrated Brier score (IBS), after which
each method is refitted on the training and validation observations.
{\color{black}
The real-data experiments use marginal Kaplan--Meier censoring weights.
When censoring depends on covariates, marginal weights need not recover
the conditional survival probabilities, and conditional censoring
weights may be required.
}
All three tree models have maximum depth two
{\color{black}
in the main experiments, with an additional comparison at depth three}.
For the fixed-size comparison, we fit the three models with
\(m\in\{0,1,2,3\}\) splits.
{\color{black}
The models use the same minimum leaf-size threshold.
}
Appendix~\ref{app:experimental-details} reports the datasets,
preprocessing, tuning grids, evaluation details, and complete benchmark
results.

{\color{black}
We compare Proposed with two other models. Common uses one tree
across all horizons without imposing monotonicity, replacing
\(\Mcone_H\) with \([0,1]^{|H|}\) in
\eqref{eq:joint-tree-problem}. Independent fits a separate tree
at each horizon using \(H=\{k\}\).

For Common, the leaf loss is
\begin{equation}
    c_H^{\mathrm{unc}}(B)
    =
    \min_{s\in[0,1]^{|H|}}
    \sum_{i\in B}
    \sum_{k\in H}
    \alpha_k w_{ik}(Z_{ik}-s_k)^2.
    \label{eq:unconstrained-leaf-objective}
\end{equation}
The corresponding tree loss is
\(C_H^{\mathrm{unc}}(t)=
\sum_{\ell\in\Leaves(t)}c_H^{\mathrm{unc}}(A_\ell)\).

The recursion in \eqref{eq:dp-recursion} and the penalized problem
in \eqref{eq:penalized-tree-problem} apply to Common using
\(c_H^{\mathrm{unc}}\) and \(C_H^{\mathrm{unc}}\), respectively.
For Independent, they are applied separately with \(H=\{k\}\).
}

{\color{black}
The minimum training losses at fixed tree size \(m\) are
\begin{equation}
    G^{\mathrm{ind}}_{A,h}(m)
    =
    \sum_{k=1}^K
    G_{A,h,\{k\}}(m),
    \label{eq:independent-fixed-size-value}
\end{equation}
\begin{equation}
    G^{\mathrm{common}}_{A,h}(m)
    =
    \min_{\substack{
        t\in\Tclass_{h,F}(A)\\
        m(t)=m
    }}
    C_F^{\mathrm{unc}}(t),
    \label{eq:common-fixed-size-value}
\end{equation}
and
\begin{equation}
    G^{\mathrm{mono}}_{A,h}(m)
    =
    G_{A,h,F}(m).
    \label{eq:monotone-fixed-size-value}
\end{equation}

For every tree size \(m\) feasible for Common and Proposed,
\begin{equation}
    G^{\mathrm{common}}_{A,h}(m)
    \le
    G^{\mathrm{mono}}_{A,h}(m).
    \label{eq:fixed-size-class-order}
\end{equation}
Common and Proposed use the same candidate tree class. The difference
\(G^{\mathrm{mono}}_{A,h}(m)-G^{\mathrm{common}}_{A,h}(m)\)
measures the additional minimum training loss from imposing
monotonicity.

Independent constructs candidate splits and checks minimum leaf
counts separately at each horizon, whereas Common uses observations
with positive IPCW weight at one or more horizons. Their candidate
tree classes can therefore differ. Consequently,
\(G^{\mathrm{common}}_{A,h}(m)-G^{\mathrm{ind}}_{A,h}(m)\)
compares the implemented methods but does not isolate the effect
of requiring a common partition.

At matched per-tree size, Independent fits \(K\) trees with \(m\)
splits each (\(Km\) splits in total), while Common and Proposed
each fit one tree with \(m\) splits.
}

\clearpage

\begin{figure}[t]
\centering
\includegraphics[width=\linewidth]{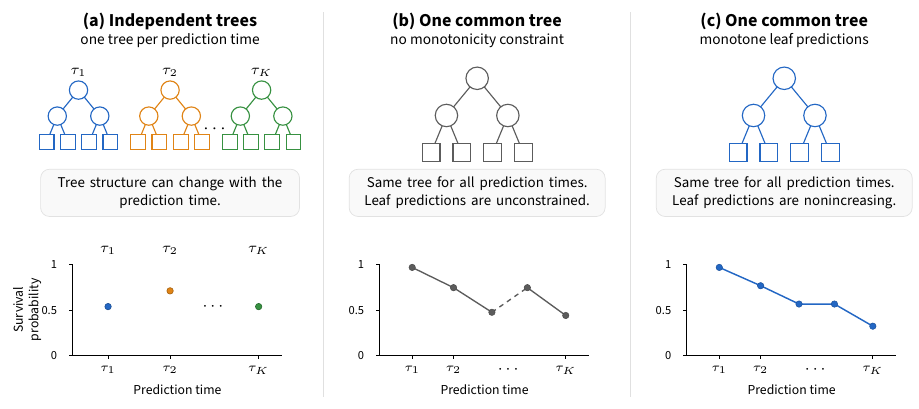}
\caption{\color{black}
Three tree models considered in the fixed-size comparison:
(a) Independent fits a separate tree at each prediction horizon;
(b) Common unconstrained uses one tree across horizons without
constraining the leaf predictions; and
(c) Proposed uses one tree across horizons and requires the survival
probabilities within each leaf to be nonincreasing. At fixed tree size,
every fitted tree has \(m\) splits.
}
\label{fig:model-class-comparison}
\end{figure}

\subsection{Replacing horizon-specific trees with one common tree}
\label{sec:shared-tree-experiment}

Table~\ref{tab:fixed-size-training-gap} reports the relative increase
in minimum training loss {\color{black}from Independent to Common},
\[
100\,
\frac{
G_{\mathrm{common}}(m)-G_{\mathrm{ind}}(m)
}{
G_{\mathrm{ind}}(m)
},
\]
averaged over the five prespecified splits.

\begin{table}[h]
\centering
\small
\caption{
Relative increase in minimum training loss
{\color{black}from Independent to Common}
at matched per-tree size. Entries are percentages averaged
over the five prespecified data splits.
}
\label{tab:fixed-size-training-gap}
\begin{tabular}{lrrr}
\toprule
Dataset & \(m=1\) & \(m=2\) & \(m=3\) \\
\midrule
Pbc3       & 1.238 & 4.210 & 5.329 \\
GBSG2      & 1.306 & 1.466 & 1.464 \\
colon      & 0.144 & 0.486 & 0.607 \\
TRACE      & 0.501 & 0.727 & 1.045 \\
veteran    & 2.533 & 4.488 & 5.824 \\
Aids2      & 0.042 & 0.153 & 0.174 \\
whas500    & 2.113 & 4.094 & 4.386 \\
flchain    & 0.081 & 0.312 & 0.552 \\
Framingham & 0.146 & 0.268 & 0.385 \\
Rossi      & 0.194 & 0.688 & 0.838 \\
\bottomrule
\end{tabular}
\end{table}

{\color{black}
Table~\ref{tab:monotonicity-training-gap} reports the corresponding
relative increase from Common to Proposed,
\[
100\,
\frac{
G_{\mathrm{mono}}(m)-G_{\mathrm{common}}(m)
}{
G_{\mathrm{common}}(m)
},
\]
averaged over the same five splits.
}

\begin{table}[h]
\centering
\small
\color{black}
\caption{
Relative increase in minimum training loss from Common to Proposed
at matched tree size. Entries are percentages averaged over the five
prespecified data splits.
}
\label{tab:monotonicity-training-gap}
\begin{tabular}{lrrr}
\toprule
Dataset & \(m=1\) & \(m=2\) & \(m=3\) \\
\midrule
Pbc3       & 0.002556 & 0.001638 & 0.008855 \\
GBSG2      & 0.000000 & 0.000000 & 0.000008 \\
colon      & 0.000000 & 0.000000 & 0.000000 \\
TRACE      & 0.000000 & 0.000000 & 0.000000 \\
veteran    & 0.000324 & 0.000223 & 0.000451 \\
Aids2      & 0.000000 & 0.000000 & 0.000000 \\
whas500    & 0.000000 & 0.004300 & 0.005704 \\
flchain    & 0.000000 & 0.000000 & 0.000000 \\
Framingham & 0.000000 & 0.000000 & 0.000000 \\
Rossi      & 0.000000 & 0.000000 & 0.000000 \\
\bottomrule
\end{tabular}
\end{table}

\begin{table}[t]
\centering
\small
\caption{
{\color{black}
Test IBS and split counts at maximum depths 2 and 3, averaged over
five prespecified data splits. Differences are Proposed minus
Independent, with standard errors and descriptive 95\% intervals
based on paired differences; the splits overlap. Independent
split counts are summed across eight horizon-specific trees.
}
}
\label{tab:sharing-tradeoff}

{\color{black}\textit{Maximum depth 2}}
\par\smallskip

\resizebox{\linewidth}{!}{%
\begin{tabular}{lrrrrr}
\toprule
Dataset &
Independent IBS &
Proposed IBS &
{\color{black}Difference, mean $\pm$ SE [95\% interval]} &
Independent splits &
Proposed splits \\
\midrule
Pbc3       & 0.0877 & 0.0870 &
{\color{black}$-0.0006 \pm 0.0039\ [-0.0113,+0.0101]$} & 14.6 & 1.6 \\
GBSG2      & 0.1495 & 0.1501 &
{\color{black}$+0.0006 \pm 0.0017\ [-0.0040,+0.0052]$} & 19.8 & 2.4 \\
colon      & 0.1531 & 0.1525 &
{\color{black}$-0.0006 \pm 0.0009\ [-0.0032,+0.0020]$} & 19.8 & 2.6 \\
TRACE      & 0.1696 & 0.1680 &
{\color{black}$-0.0016 \pm 0.0026\ [-0.0089,+0.0058]$} & 17.0 & 2.2 \\
veteran    & 0.1838 & 0.1979 &
{\color{black}$+0.0141 \pm 0.0147\ [-0.0266,+0.0548]$} & 24.0 & 1.6 \\
Aids2      & 0.1911 & 0.1905 &
{\color{black}$-0.0006 \pm 0.0006\ [-0.0023,+0.0011]$} & 15.8 & 1.2 \\
whas500    & 0.1557 & 0.1518 &
{\color{black}$-0.0038 \pm 0.0094\ [-0.0300,+0.0223]$} & 5.6 & 2.0 \\
flchain    & 0.0839 & 0.0846 &
{\color{black}$+0.0006 \pm 0.0005\ [-0.0008,+0.0020]$} & 22.6 & 2.8 \\
Framingham & 0.1106 & 0.1108 &
{\color{black}$+0.0002 \pm 0.0004\ [-0.0010,+0.0014]$} & 24.0 & 2.6 \\
Rossi      & 0.0932 & 0.0928 &
{\color{black}$-0.0004 \pm 0.0004\ [-0.0015,+0.0007]$} & 0.0 & 0.6 \\
\bottomrule
\end{tabular}%
}

\medskip

{\color{black}
\textit{Maximum depth 3}
\par\smallskip

\resizebox{\linewidth}{!}{%
\begin{tabular}{lrrrrr}
\toprule
Dataset &
Independent IBS &
Proposed IBS &
Difference, mean $\pm$ SE [95\% interval] &
Independent splits &
Proposed splits \\
\midrule
Pbc3       & 0.0910 & 0.0898 &
$-0.0012 \pm 0.0028\ [-0.0090,+0.0067]$ & 19.8 & 2.6 \\
GBSG2      & 0.1528 & 0.1540 &
$+0.0013 \pm 0.0044\ [-0.0109,+0.0135]$ & 2.8 & 4.4 \\
colon      & 0.1566 & 0.1539 &
$-0.0026 \pm 0.0011\ [-0.0058,+0.0005]$ & 34.8 & 3.2 \\
TRACE      & 0.1640 & 0.1665 &
$+0.0026 \pm 0.0037\ [-0.0077,+0.0129]$ & 41.8 & 3.8 \\
veteran    & 0.2270 & 0.1914 &
$-0.0356 \pm 0.0164\ [-0.0811,+0.0099]$ & 38.2 & 2.4 \\
Aids2      & 0.1914 & 0.1903 &
$-0.0012 \pm 0.0006\ [-0.0027,+0.0004]$ & 23.4 & 1.0 \\
whas500    & 0.1525 & 0.1540 &
$+0.0015 \pm 0.0057\ [-0.0144,+0.0174]$ & 1.6 & 1.8 \\
flchain    & 0.0814 & 0.0809 &
$-0.0005 \pm 0.0002\ [-0.0012,+0.0001]$ & 50.4 & 6.0 \\
Framingham & 0.1084 & 0.1084 &
$+0.0001 \pm 0.0006\ [-0.0016,+0.0017]$ & 56.0 & 5.6 \\
Rossi      & 0.0932 & 0.0932 &
$0.0000 \pm 0.0000\ [0.0000,0.0000]$ & 0.0 & 0.0 \\
\bottomrule
\end{tabular}%
}
}
\end{table}

At three splits, the mean relative increase in minimum training loss
{\color{black}from Independent to Common} ranges from \(0.174\%\) to
\(5.824\%\) across datasets.
{\color{black}
The largest mean increase from Common to Proposed is \(0.008855\%\),
for Pbc3 at \(m=3\), indicating little additional training loss from
monotonicity. 

The Independent--Common difference increases with \(m\)
for nine of the ten datasets. GBSG2 is the exception, decreasing from
\(1.466\%\) at \(m=2\) to \(1.464\%\) at \(m=3\). In 19 of the 20
comparisons between consecutive tree sizes, increasing \(m\) reduces
the mean training loss more for Independent than for Common.
Independent allows different splits at each horizon, whereas Common
uses one partition.

For veteran, the Independent--Common difference at \(m=3\) ranges
from \(4.736\%\) to \(7.079\%\) across the five splits, with a mean
of \(5.824\%\). The Independent trees use different root splits
across the eight horizons. In the first data split, all eight horizons
contribute to the training loss difference, with no single horizon
accounting for most of it.
}

Table~\ref{tab:sharing-tradeoff} gives the corresponding held-out
comparison after model selection.
{\color{black}
At depth 2, IBS differences are small on most datasets, with veteran
showing the largest increase under Proposed. We repeated the
comparison at maximum depth 3, allowing up to seven splits and
eight leaves per tree, using the same datasets, data splits,
prediction horizons, censoring adjustment, and tuning procedure.
At depth 3, nine datasets have absolute mean IBS differences below
\(0.003\).
{\color{black}
For veteran, the difference changes from \(+0.0141\)
at depth 2 to \(-0.0356\) at depth 3.
This change mainly reflects higher test IBS for Independent
at depth 3 in all five splits, while Proposed's mean IBS
changes much less. The small sample size of veteran
(137 observations) may contribute to this sensitivity.
}
The results are limited to maximum depths 2 and 3.
}

\paragraph{Post-hoc monotonicity and subgroup definitions.}

{\color{black}
To examine whether correcting Independent predictions for monotonicity
also produces common subgroups across horizons, we apply weighted
isotonic projection to each subject's horizon-specific survival
predictions.
At maximum depth 2, post-hoc projection reduced test IBS in 41 of
50 dataset--split comparisons and left it unchanged in nine within
\(\varepsilon_{\mathrm{mono}}=10^{-12}\).
All detected monotonicity violations were removed.
After projection, Independent had lower mean test IBS than Proposed
on seven of the ten datasets (Table~\ref{tab:posthoc-ibs}).
The projection changes predicted probabilities but not the fitted
trees, split rules, paths, or subgroup assignments.
Proposed uses one partition across horizons.
Appendix~\ref{app:evaluation-details} reports the per-dataset IBS
comparison and paired uncertainty estimates
(Tables~\ref{tab:posthoc-ibs} and~\ref{tab:posthoc-ibs-uncertainty}).
Table~\ref{tab:posthoc-structure} reports the number of distinct
split rules across horizon-specific trees and the average number
of distinct paths per subject.
}

\begin{table}[h]
\centering
\small
\caption{
{\color{black}
Distinct split rules across Independent trees fitted at different
prediction horizons and average distinct paths per subject.
These quantities are unchanged by isotonic correction.
}
Entries are averaged over the five prespecified data splits.
}
\label{tab:posthoc-structure}
\begin{tabular}{lrr}
\toprule
Dataset &
Distinct split rules &
Distinct paths / subject \\
\midrule
Pbc3       & 10.6 & 5.00 \\
GBSG2      & 10.2 & 5.56 \\
colon      & 7.2  & 4.19 \\
TRACE      & 9.0  & 5.72 \\
veteran    & 12.2 & 6.93 \\
Aids2      & 8.6  & 5.27 \\
whas500    & 3.6  & 2.60 \\
flchain    & 12.2 & 6.04 \\
Framingham & 15.0 & 6.90 \\
Rossi      & 0.0  & 1.00 \\
\bottomrule
\end{tabular}
\end{table}

In the nine datasets with nontrivial horizon-specific trees,
Independent uses on average \(3.6\) to \(15.0\) distinct split rules,
and subjects follow on average \(2.60\) to \(6.93\) distinct
root-to-leaf paths across horizons. Rossi contains no splits.
Therefore, correcting the predicted survival probabilities after
fitting does not provide the common subgroup definitions obtained from
one tree used at every horizon.

\subsection{Simulation study}
\label{sec:simulation-study}

The benchmark datasets do not reveal the generating partition, so we
compare Proposed and Independent in three simulation settings with
known survival probabilities. S1 uses a fixed partition and fixed
effects, S2 keeps the partition fixed while changing the leaf effects
over time, and S3 changes the generating partition during follow-up.
Each scenario contains 400 simulated datasets; the complete design is
given in Appendix~\ref{app:simulation-details}.

\begin{table}[h]
\centering
\small
\caption{
Paired simulation contrasts in oracle integrated squared error.
Negative values favor Proposed. Entries are means and standard errors
over 400 datasets per scenario.
}
\label{tab:simulation-contrasts}
\begin{tabular}{llr}
\toprule
Scenario & Generating structure & $\Delta$ oracle ISE $(10^{-3})$ \\
\midrule
S1 & Fixed partition and effects       & $-2.150\pm0.235$ \\
S2 & Fixed partition, changing effects & $+0.636\pm0.148$ \\
S3 & Changing partition                & $-0.227\pm0.178$ \\
\bottomrule
\end{tabular}
\end{table}

Proposed has lower ISE in S1, where both the generating partition and
leaf effects remain fixed. In S2, the generating partition remains
fixed but the leaf effects change over time, and the horizon-specific
trees have lower ISE.
{\color{black}
In 316 of the 400 simulations, both final refitted models have no
splits and yield the same ISE within numerical precision.
}
{\color{black}Most of the mean ISE difference arises}
{\color{black}when the final Proposed model has splits while the final
Independent model has none}, {\color{black}consistent
with differences in finite-sample fitting and validation-based model
selection.
}
In S3, the generating partition changes and the
estimated ISE difference is small relative to its standard error. Thus,
a fixed generating partition is not sufficient to determine the
predictive effect of requiring one common tree. A sensitivity analysis
with covariate-dependent censoring found lower ISE when conditional
rather than marginal censoring weights were used, consistent with the
population analysis in Section~\ref{sec:statistical-properties}; details
are reported in Appendix~\ref{app:simulation-details}.

\subsection{Application to multi-horizon mortgage termination prediction}
\label{sec:financial-application}

{\color{black}We use 49,987 Freddie Mac mortgages originated in 2012,
12 origination predictors, six termination
horizons (6, 12, 24, 36, 48, and 60 months), and five prespecified
training, validation, and test splits. Appendix~\ref{app:mortgage-details}
reports cohort, fitting, and subgroup details and the IBS comparison
(Table~\ref{tab:freddie-predictive-context}).}

\begin{figure}[h]
\centering
\begin{tikzpicture}[
scale=0.88,
transform shape,
decision/.style={
draw=gray!70!black,
rounded corners=3pt,
fill=gray!8,
minimum width=2.8cm,
minimum height=0.72cm,
align=center,
font=\scriptsize
},
leaf/.style={
draw=blue!70!black,
rounded corners=3pt,
fill=blue!6,
minimum width=1.65cm,
minimum height=0.72cm,
align=center,
font=\scriptsize
},
edge/.style={
draw=gray!70!black,
line width=0.7pt
},
profileA/.style={
draw=gray!70!black,
line width=1.0pt
},
profileB/.style={
draw=gray!70!black,
line width=1.0pt,
dashed
},
profileC/.style={
draw=blue!55!black,
line width=1.0pt,
dashed
},
profileD/.style={
draw=blue!80!black,
line width=1.2pt
}
]

\node[font=\small\bfseries,text=black] at (-4.0,1.0)
{(a) Common tree};

\node[decision] (root) at (-4.0,0)
{UPB \(\leq \$393{,}500\)?};

\node[decision] (leftsplit) at (-6.0,-1.55)
{UPB \(\leq \$194{,}500\)?};

\node[decision] (rightsplit) at (-2.0,-1.55)
{Rate \(\leq 3.7625\)?};

\draw[edge]
(root.south) -- (-4.0,-0.70) -- (leftsplit.north);

\draw[edge]
(root.south) -- (-4.0,-0.70) -- (rightsplit.north);

\node[font=\scriptsize,text=black]
at (-5.15,-0.82) {Yes};

\node[font=\scriptsize,text=black]
at (-2.85,-0.82) {No};

\node[leaf] (l1) at (-7.0,-3.15)
{L1\\Low UPB};

\node[leaf] (l2) at (-5.0,-3.15)
{L2\\Mid UPB};

\node[leaf] (l3) at (-3.0,-3.15)
{L3\\High UPB\\lower rate};

\node[leaf] (l4) at (-1.0,-3.15)
{L4\\High UPB\\higher rate};

\draw[edge]
(leftsplit.south) -- (-6.0,-2.28) -- (l1.north);

\draw[edge]
(leftsplit.south) -- (-6.0,-2.28) -- (l2.north);

\draw[edge]
(rightsplit.south) -- (-2.0,-2.28) -- (l3.north);

\draw[edge]
(rightsplit.south) -- (-2.0,-2.28) -- (l4.north);

\node[font=\scriptsize,text=black]
at (-6.65,-2.38) {Yes};

\node[font=\scriptsize,text=black]
at (-5.35,-2.38) {No};

\node[font=\scriptsize,text=black]
at (-2.65,-2.38) {Yes};

\node[font=\scriptsize,text=black]
at (-1.35,-2.38) {No};

\node[font=\small\bfseries,text=black] at (4.0,1.0)
{(b) Leaf termination profiles};

\begin{scope}[
shift={(1.15,-3.55)},
x=0.88cm,
y=0.057cm
]

\draw[gray!65,->]
(0,0) -- (5.65,0);

\draw[gray!65,->]
(0,0) -- (0,61);

\foreach \y in {0,20,40,60}{
    \draw[gray!55] (0.08,\y) -- (-0.08,\y);
    \node[
    font=\scriptsize,
    anchor=east,
    text=black
    ] at (-0.15,\y) {\y};
}

\foreach \x/\labx in {
0/6,
1/12,
2/24,
3/36,
4/48,
5/60
}{
    \draw[gray!55] (\x,0.8) -- (\x,-0.8);
    \node[
    font=\scriptsize,
    anchor=north,
    text=black
    ] at (\x,-2.0) {\labx};
}

\node[
font=\scriptsize,
text=black
] at (2.5,-13.0)
{Months};

\node[
font=\scriptsize,
rotate=90,
text=black
] at (-0.72,30)
{Cumulative termination (\%)};

\draw[profileA]
plot coordinates {
(0,1.14)
(1,3.44)
(2,8.66)
(3,15.39)
(4,23.39)
(5,31.60)
};

\draw[profileB]
plot coordinates {
(0,2.19)
(1,6.59)
(2,11.97)
(3,19.17)
(4,27.96)
(5,36.73)
};

\draw[profileC]
plot coordinates {
(0,4.80)
(1,10.02)
(2,14.77)
(3,20.64)
(4,28.41)
(5,34.88)
};

\draw[profileD]
plot coordinates {
(0,7.34)
(1,19.81)
(2,27.08)
(3,36.10)
(4,44.29)
(5,54.42)
};

\node[
font=\scriptsize,
anchor=west,
text=gray!70!black
] at (5.08,30.5) {L1};

\node[
font=\scriptsize,
anchor=west,
text=gray!70!black
] at (5.08,38.2) {L2};

\node[
font=\scriptsize,
anchor=west,
text=blue!55!black
] at (5.08,34.0) {L3};

\node[
font=\scriptsize,
anchor=west,
text=blue!80!black
] at (5.08,54.5) {L4};

\end{scope}

\end{tikzpicture}

\caption{
Common tree and fitted cumulative termination profiles for the first
prespecified Freddie Mac data split. The same tree assigns each
mortgage to one leaf at every prediction horizon, and the profile
attached to that leaf shows how its estimated cumulative termination
probability evolves from 6 to 60 months.
}
\label{fig:freddie-seed1}
\end{figure}
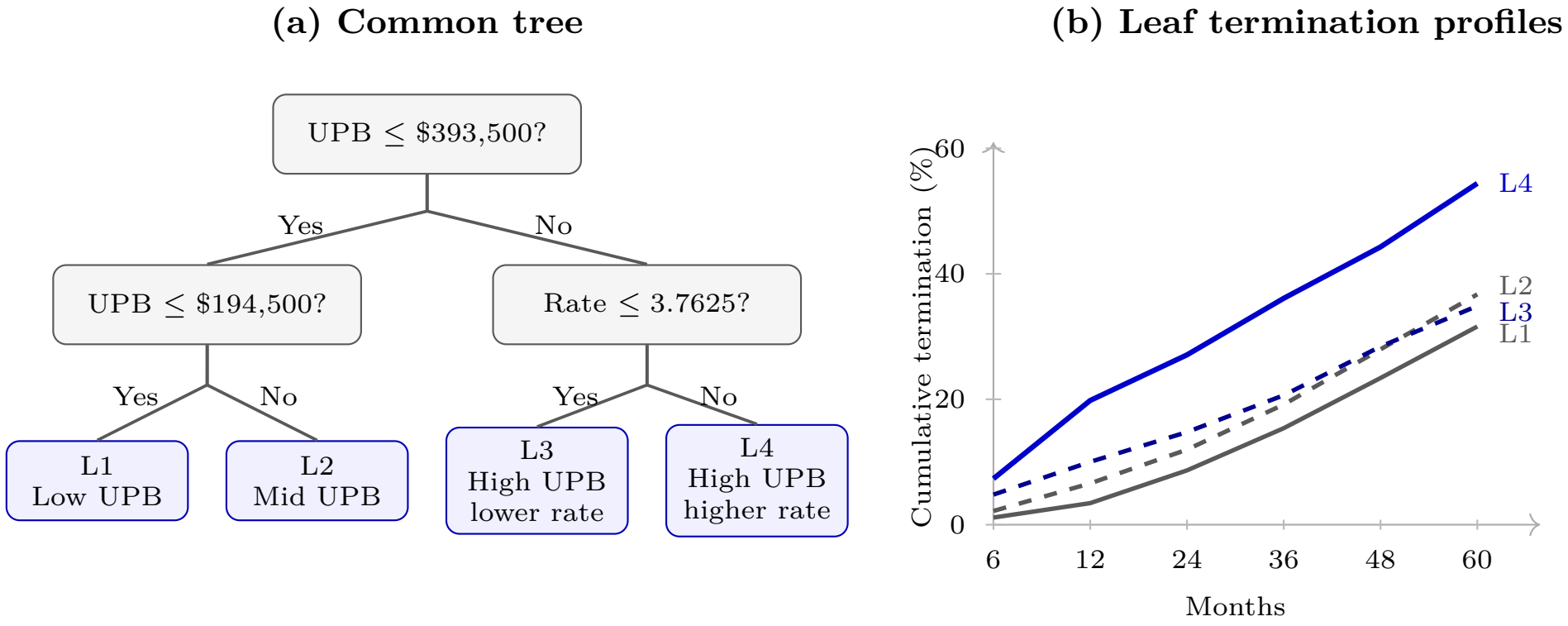

{\color{black}All five Proposed trees split first on original unpaid
principal balance (UPB). Four have three splits; original interest rate
divides the higher-UPB branch}.
{\color{black}Figure~\ref{fig:freddie-seed1} shows the first prespecified split,
which was not selected using test performance.}
The high-UPB, higher-rate subgroup has the highest cumulative
termination probability throughout the prediction window.
{\color{black}The high-UPB, lower-rate subgroup has higher cumulative
termination probability than the intermediate-UPB subgroup through
month 48, but lower by month 60; subgroup definitions remain fixed}.

{\color{black} \paragraph{Practical implications.}
A common-partition tree may be useful when the same subgroup definitions are needed across prediction horizons. It provides one survival profile for each subgroup, as illustrated in the mortgage application. When common subgroup definitions are not required, horizon-specific trees remain an alternative, and predictive performance can be compared using held-out data.}

\section{Conclusion}
\label{sec:conclusion}

We {\color{black}compared one common tree with horizon-specific trees}. At matched
{\color{black}per-tree} size, {\color{black}the Independent--Common minimum
training loss difference varies across datasets, while monotonicity
adds little loss}. Held-out IBS differences are
small on most datasets {\color{black}at maximum depths 2 and 3}.
Post-hoc isotonic correction makes {\color{black}predictions} monotone but
leaves {\color{black}trees, paths}, and leaf assignments unchanged, so
subgroup definitions can {\color{black}vary across horizons}.
{\color{black}In the simulations, a fixed generating partition does not
determine whether a common tree predicts better}.

\clearpage
\appendix

\section{Experimental Details and Full Results}
\label{app:experimental-details}

\subsection{Benchmark datasets and preprocessing}
\label{app:benchmark-details}

The real-data benchmark uses Pbc3, GBSG2, colon, TRACE, veteran,
Aids2, whas500, flchain, Framingham, and Rossi.
Table~\ref{tab:benchmark-datasets} reports the sample size, number of
predictors supplied to the fitted models, number of observed events,
and censoring rate. Predictor counts refer to the final preprocessed
inputs used for model fitting and exclude identifiers, event time, and
event indicator.

\begin{table}[h]
\centering
\small
\caption{
Real-world survival datasets used in the benchmark. The number of
features refers to the predictors supplied to the fitted models after
preprocessing.
}
\label{tab:benchmark-datasets}
\begin{tabular}{lrrrr}
\toprule
Dataset &
Observations &
Features &
Events &
Censoring (\%) \\
\midrule
Pbc3        & 349   & 11 & 61    & 82.5 \\
GBSG2       & 686   & 8  & 299   & 56.4 \\
colon       & 929   & 12 & 452   & 51.3 \\
TRACE       & 1,878 & 6  & 958   & 49.0 \\
veteran     & 137   & 8  & 128   & 6.6 \\
Aids2       & 2,839 & 12 & 1,761 & 38.0 \\
whas500     & 461   & 15 & 176   & 61.8 \\
flchain     & 7,874 & 8  & 2,169 & 72.5 \\
Framingham  & 4,699 & 17 & 1,473 & 68.7 \\
Rossi       & 432   & 26 & 114   & 73.6 \\
\bottomrule
\end{tabular}
\end{table}

The benchmark datasets were obtained in standardized form through
SurvSet~\citep{drysdale2022survset}. Dataset-specific references are
Pbc3~\citep{lombard1993cyclosporin},
GBSG2~\citep{schumacher1994randomized},
colon~\citep{moertel1990levamisole}, and
TRACE~\citep{jensen1997trace}. The remaining datasets originate from
the R \texttt{survival} package for veteran and flchain,
\texttt{MASS} for Aids2, \texttt{smoothHR} for whas500,
\texttt{RcmdrPlugin.survival} for Rossi, and the Vanderbilt
distribution for Framingham. Corresponding references are
veteran~\citep{prentice1973exponential},
Aids2~\citep{ripley1994aids},
whas500~\citep{hosmer2008applied},
flchain~\citep{dispenzieri2012free},
Framingham~\citep{mahmood2014framingham}, and
Rossi~\citep{rossi1980money}.

Pbc3, GBSG2, colon, and TRACE use prespecified minimum leaf sizes of
\(10\), \(15\), \(20\), and \(40\), respectively; for the remaining
datasets, the minimum leaf size is fixed before model fitting as
\[
\max\left\{10,\left\lceil0.02n\right\rceil\right\}.
\]
All three tree models use maximum depth two {\color{black}in the main experiments}. Missing numerical
predictors are median imputed using the fitting sample, and predictors
unavailable at the prediction origin are excluded. In flchain, the
cause-of-death grouping is excluded and only one representation of
sample year is retained; in whas500, length of stay is excluded because
it is unavailable at admission. The Rossi data are reduced to one
observation per individual, and the time-varying employment indicator
and interval endpoint are not used as baseline predictors.

\subsection{Evaluation and model selection}
\label{app:evaluation-details}

Eight prediction horizons are selected from prespecified quantiles
spanning \(0.10\) through \(0.75\) of the observed event times in the
training sample and remain fixed during validation, final refitting,
and test evaluation. The integration weights correspond to the
trapezoidal rule on this grid {\color{black}and are normalized to sum to one}:
\[
\alpha_1
=
\frac{\tau_2-\tau_1}{2{\color{black}(\tau_K-\tau_1)}},
\qquad
\alpha_K
=
\frac{\tau_K-\tau_{K-1}}{2{\color{black}(\tau_K-\tau_1)}},
\]
and, for \(1<k<K\),
\[
\alpha_k
=
\frac{\tau_{k+1}-\tau_{k-1}}{2{\color{black}(\tau_K-\tau_1)}}.
\]
For a test sample \(\mathcal I\), the Brier score at prediction horizon
\(\tau_k\) is
\[
\operatorname{BS}_k
=
\frac{
    \sum_{i\in\mathcal I}
    w_{ik}
    \left(
        Z_{ik}-\widehat S_i(\tau_k)
    \right)^2
}{
    \sum_{i\in\mathcal I}w_{ik}
},
\]
and
\[
\mathrm{IBS}
=
\frac{
    \sum_{k=1}^K
    \alpha_k\operatorname{BS}_k
}{
    \sum_{k=1}^K\alpha_k
}.
\]

For the numerical tolerance
\(\varepsilon_{\mathrm{mono}}=10^{-12}\), the temporal violation rate is
\[
\mathrm{Viol}
=
\frac{1}{|\mathcal I|}
\sum_{i\in\mathcal I}
\mathbf{1}
\left\{
    \max_{1\leq k<K}
    \bigl[
      \widehat S_i(\tau_{k+1})-\widehat S_i(\tau_k)
    \bigr]
    >\varepsilon_{\mathrm{mono}}
\right\}.
\]
For the post-hoc analysis in Table~\ref{tab:posthoc-structure}, each
subject's eight Independent predictions are projected onto the
nonincreasing cone using the same integration weights. The projection
changes only the predicted probabilities; the fitted trees, split
rules, root-to-leaf paths, and leaf assignments remain unchanged.
Distinct split rules is the number of different split rules used across
the eight horizon-specific trees. Distinct paths per subject is the
number of different root-to-leaf paths followed by the same subject
across horizons, averaged over subjects.

{\color{black}
Tables~\ref{tab:posthoc-ibs} and~\ref{tab:posthoc-ibs-uncertainty}
report held-out IBS after this projection at maximum depth 2.
The projection uses only the fitted predictions and fixed integration
weights, without test outcomes. Differences are computed before rounding.
}

\begin{table}[ht]
\centering
\small
{\color{black}
\caption{Test IBS before and after post-hoc weighted isotonic projection
at maximum depth 2. Entries are means over five predefined test splits.
The differences are post-hoc minus raw Independent IBS and Proposed
minus post-hoc Independent IBS.}
\label{tab:posthoc-ibs}
\begin{tabular}{lrrrrr}
\toprule
Dataset & \shortstack{Independent\\raw IBS} &
\shortstack{Independent\\post-hoc IBS} &
\shortstack{Proposed\\IBS} &
\shortstack{Post-hoc\\minus raw} &
\shortstack{Proposed\\minus post-hoc} \\
\midrule
Pbc3 & $0.087654$ & $0.082937$ & $0.087023$ & $-0.004717$ & $+0.004086$ \\
GBSG2 & $0.149527$ & $0.147955$ & $0.150124$ & $-0.001571$ & $+0.002169$ \\
colon & $0.153127$ & $0.152028$ & $0.152504$ & $-0.001099$ & $+0.000476$ \\
TRACE & $0.169633$ & $0.167320$ & $0.168045$ & $-0.002313$ & $+0.000726$ \\
veteran & $0.183767$ & $0.176307$ & $0.197887$ & $-0.007459$ & $+0.021580$ \\
Aids2 & $0.191133$ & $0.191005$ & $0.190539$ & $-0.000128$ & $-0.000466$ \\
whas500 & $0.155679$ & $0.152507$ & $0.151834$ & $-0.003172$ & $-0.000672$ \\
flchain & $0.083937$ & $0.082935$ & $0.084562$ & $-0.001002$ & $+0.001627$ \\
Framingham & $0.110574$ & $0.109513$ & $0.110798$ & $-0.001061$ & $+0.001285$ \\
Rossi & $0.093237$ & $0.093237$ & $0.092832$ & $0.000000$ & $-0.000406$ \\
\bottomrule
\end{tabular}
}
\end{table}

\begin{table}[ht]
\centering
\small
{\color{black}
\caption{Paired IBS differences for the comparison in
Table~\ref{tab:posthoc-ibs}. Entries are mean $\pm$ standard error
and descriptive 95\% $t$ intervals over five overlapping test splits.
Intervals use four degrees of freedom; the splits are not independent.}
\label{tab:posthoc-ibs-uncertainty}
\begin{tabular}{lrr}
\toprule
Dataset & \shortstack{Post-hoc minus raw\\mean $\pm$ SE [95\% interval]} &
\shortstack{Proposed minus post-hoc\\mean $\pm$ SE [95\% interval]} \\
\midrule
Pbc3 & $-0.004717 \pm 0.001939\ [-0.010102,+0.000667]$ & $+0.004086 \pm 0.003115\ [-0.004562,+0.012735]$ \\
GBSG2 & $-0.001571 \pm 0.000331\ [-0.002491,-0.000652]$ & $+0.002169 \pm 0.001490\ [-0.001968,+0.006305]$ \\
colon & $-0.001099 \pm 0.000328\ [-0.002010,-0.000189]$ & $+0.000476 \pm 0.000803\ [-0.001755,+0.002707]$ \\
TRACE & $-0.002313 \pm 0.000501\ [-0.003703,-0.000923]$ & $+0.000726 \pm 0.002821\ [-0.007106,+0.008557]$ \\
veteran & $-0.007459 \pm 0.001609\ [-0.011928,-0.002990]$ & $+0.021580 \pm 0.013070\ [-0.014707,+0.057867]$ \\
Aids2 & $-0.000128 \pm 0.000023\ [-0.000192,-0.000064]$ & $-0.000466 \pm 0.000604\ [-0.002143,+0.001212]$ \\
whas500 & $-0.003172 \pm 0.002155\ [-0.009155,+0.002810]$ & $-0.000672 \pm 0.011325\ [-0.032116,+0.030771]$ \\
flchain & $-0.001002 \pm 0.000090\ [-0.001253,-0.000751]$ & $+0.001627 \pm 0.000480\ [+0.000294,+0.002961]$ \\
Framingham & $-0.001061 \pm 0.000176\ [-0.001550,-0.000572]$ & $+0.001285 \pm 0.000542\ [-0.000218,+0.002789]$ \\
Rossi & $0.000000 \pm 0.000000\ [0.000000,0.000000]$ & $-0.000406 \pm 0.000406\ [-0.001532,+0.000721]$ \\
\bottomrule
\end{tabular}
}
\end{table}

Tree size is controlled during model selection by the penalty
\(\lambda\) in \eqref{eq:penalized-tree-problem}, with the penalty
selected using validation IBS. For Independent, a single penalty is
selected using validation IBS across the eight horizon-specific trees.
Let \(\lambda_{\mathrm{train}}\) denote the selected penalty on the
training sample. For the final refit on the combined training and
validation observations, the penalty is rescaled according to
\[
\lambda_{\mathrm{refit},H}
=
\lambda_{\mathrm{train}}
\frac{
    \mathcal W_H(\mathrm{training}\cup\mathrm{validation})
}{
    \mathcal W_H(\mathrm{training})
},
\qquad
\mathcal W_H(A)
=
\sum_{i\in A}
\sum_{k\in H}
\alpha_k w_{ik}^{(A)}.
\]
{\color{black}All three methods use \(H=F\) for this rescaling. Each
Independent fit at horizon \(\tau_k\) uses the scalar penalty
\(\lambda_{\mathrm{refit},F}/\alpha_k\).} {\color{black}For Pbc3}, the three tree models use the regularization grid
\[
\{0,1,2,{\color{black}3},5,10,20\},
\]
whereas the {\color{black}nine} remaining datasets use
\[
\{0,1,2,5,10,20,40\}.
\]

\subsection{Comparison methods and full benchmark results}
\label{app:benchmark-results}

Cox proportional hazards regression and random survival forests (RSF)
provide general survival prediction comparisons, while SurTree and
Optimal Sparse Survival Trees (OSST) provide comparisons with methods
that also return a single survival tree. All methods are evaluated at
the same prediction horizons using held-out IBS. Cox and RSF are
implemented with \texttt{scikit-survival 0.28.0}. Cox uses ridge
penalties
\[
\{0,10^{-6},10^{-4},10^{-2},10^{-1},1,10\},
\]
with Breslow ties. RSF uses \(500\) trees and tunes
\[
\texttt{max\_features}\in\{\texttt{sqrt},0.5\},
\qquad
\texttt{min\_samples\_leaf}\in\{3,10,20\}.
\]
SurTree is implemented with \texttt{PySTreeD 1.3.8}, uses maximum
depth two, and tunes
\[
\texttt{max\_num\_nodes}\in\{0,1,2,3\}.
\]
OSST is implemented with \texttt{osst 0.1.8} and tunes its
regularization parameter over
\[
\{0.001,0.0025,0.005,0.01,0.02\}.
\]
SurTree and OSST use the same prespecified minimum leaf sizes as the
tree comparisons in the benchmark.

\begin{table}[h]
\centering
\small
\caption{
Out-of-sample integrated Brier score for the comparison methods.
Entries are means and standard errors over five prespecified test
splits. Lower values are better.
}
\label{tab:appendix-external-baselines}
\begin{tabular}{lccccc}
\toprule
Dataset &
Cox &
RSF &
SurTree &
OSST &
Proposed \\
\midrule
Pbc3
& 0.0663 $\pm$ 0.0051
& 0.0671 $\pm$ 0.0047
& 0.0810 $\pm$ 0.0052
& 0.0828 $\pm$ 0.0070
& 0.0870 $\pm$ 0.0105 \\

GBSG2
& 0.1432 $\pm$ 0.0056
& 0.1390 $\pm$ 0.0043
& 0.1452 $\pm$ 0.0041
& 0.1478 $\pm$ 0.0033
& 0.1501 $\pm$ 0.0046 \\

colon
& 0.1491 $\pm$ 0.0048
& 0.1475 $\pm$ 0.0038
& 0.1525 $\pm$ 0.0039
& 0.1530 $\pm$ 0.0041
& 0.1525 $\pm$ 0.0050 \\

TRACE
& 0.1480 $\pm$ 0.0014
& 0.1484 $\pm$ 0.0015
& 0.1679 $\pm$ 0.0023
& 0.1666 $\pm$ 0.0043
& 0.1680 $\pm$ 0.0047 \\

veteran
& 0.1695 $\pm$ 0.0050
& 0.1640 $\pm$ 0.0064
& 0.1953 $\pm$ 0.0120
& 0.2069 $\pm$ 0.0095
& 0.1979 $\pm$ 0.0130 \\

Aids2
& 0.1899 $\pm$ 0.0021
& 0.1894 $\pm$ 0.0015
& 0.1930 $\pm$ 0.0018
& 0.1937 $\pm$ 0.0019
& 0.1905 $\pm$ 0.0015 \\

whas500
& 0.1358 $\pm$ 0.0033
& 0.1278 $\pm$ 0.0034
& 0.1412 $\pm$ 0.0066
& 0.1451 $\pm$ 0.0041
& 0.1518 $\pm$ 0.0100 \\

flchain
& 0.0792 $\pm$ 0.0013
& 0.0790 $\pm$ 0.0012
& 0.0860 $\pm$ 0.0012
& 0.0845 $\pm$ 0.0009
& 0.0846 $\pm$ 0.0013 \\

Framingham
& 0.1026 $\pm$ 0.0018
& 0.1037 $\pm$ 0.0019
& 0.1093 $\pm$ 0.0025
& 0.1112 $\pm$ 0.0019
& 0.1108 $\pm$ 0.0021 \\

Rossi
& 0.0976 $\pm$ 0.0082
& 0.0919 $\pm$ 0.0072
& 0.0935 $\pm$ 0.0077
& 0.0930 $\pm$ 0.0075
& 0.0928 $\pm$ 0.0076 \\
\bottomrule
\end{tabular}
\end{table}

Table~\ref{tab:appendix-sharing-ablation} gives the complete comparison
among the three tree models. Independent fits one tree at each horizon,
Common unconstrained uses one tree across all horizons without
constraining the leaf survival probabilities, and Proposed additionally
requires nonincreasing survival probabilities. The table complements
the fixed-size comparison in the main text by reporting held-out IBS,
fitted tree size, and monotonicity violations after model selection.

\begin{table}[h]
\centering
\small
\caption{
Complete comparison among Independent, Common unconstrained, and
Proposed. Entries are means over five prespecified test splits. For
Independent, total splits are summed across the eight horizon-specific
trees.
}
\label{tab:appendix-sharing-ablation}
\begin{tabular}{llrrr}
\toprule
Dataset &
Model &
IBS &
Total splits &
Violation rate \\
\midrule
Pbc3
& Independent          & 0.087654 & 14.6 & 0.768116 \\
& Common unconstrained & 0.087024 & 1.6  & 0.298551 \\
& Proposed             & 0.087023 & 1.6  & 0 \\

\addlinespace
GBSG2
& Independent          & 0.149527 & 19.8 & 0.656934 \\
& Common unconstrained & 0.150124 & 2.4  & 0.002920 \\
& Proposed             & 0.150124 & 2.4  & 0 \\

\addlinespace
colon
& Independent          & 0.153127 & 19.8 & 0.390270 \\
& Common unconstrained & 0.152504 & 2.6  & 0.012973 \\
& Proposed             & 0.152504 & 2.6  & 0 \\

\addlinespace
TRACE
& Independent          & 0.169633 & 17.0 & 0.783467 \\
& Common unconstrained & 0.168045 & 2.2  & 0.004800 \\
& Proposed             & 0.168045 & 2.2  & 0 \\

\addlinespace
veteran
& Independent          & 0.183767 & 24.0 & 0.933333 \\
& Common unconstrained & 0.197887 & 1.6  & 0.170370 \\
& Proposed             & 0.197887 & 1.6  & 0 \\

\addlinespace
Aids2
& Independent          & 0.191133 & 15.8 & 0.146032 \\
& Common unconstrained & 0.190539 & 1.2  & 0 \\
& Proposed             & 0.190539 & 1.2  & 0 \\

\addlinespace
whas500
& Independent          & 0.155679 & 5.6 & 0.367391 \\
& Common unconstrained & 0.151838 & 2.0 & 0.147826 \\
& Proposed             & 0.151834 & 2.0 & 0 \\

\addlinespace
flchain
& Independent          & 0.083937 & 22.6 & 0.838349 \\
& Common unconstrained & 0.084562 & 2.8  & 0 \\
& Proposed             & 0.084562 & 2.8  & 0 \\

\addlinespace
Framingham
& Independent          & 0.110574 & 24.0 & 0.664537 \\
& Common unconstrained & 0.110798 & 2.6  & 0 \\
& Proposed             & 0.110798 & 2.6  & 0 \\

\addlinespace
Rossi
& Independent          & 0.093237 & 0.0 & 0 \\
& Common unconstrained & 0.092832 & 0.6 & 0 \\
& Proposed             & 0.092832 & 0.6 & 0 \\
\bottomrule
\end{tabular}
\end{table}

\subsection{Simulation design and full results}
\label{app:simulation-details}

The simulations use six independent covariates,
\[
X_j\sim\operatorname{Uniform}(0,1),
\qquad
j=0,\ldots,5,
\]
and prediction horizons
\[
(0.5,1,1.5,2,3,4,5,6).
\]
Event times follow a piecewise exponential model with baseline hazards
\[
(0.12,0.14,0.16,0.18,0.20,0.18,0.16,0.14)
\]
over intervals of widths
\[
(0.5,0.5,0.5,0.5,1,1,1,1).
\]
For an observation assigned score \(q_k(x)\) in interval \(k\),
\[
h_k(x)=h_{0k}\exp\{\gamma q_k(x)\},
\]
where \(\gamma=0.45\) for the moderate-signal setting and
\(\gamma=0.90\) for the strong-signal setting. After the final
prediction horizon at \(t=6\), {\color{black}the hazard remains
\(0.14\exp\{\gamma q_8(x)\}\).}

All generating tree splits use threshold \(0.5\). In S1, the same
depth-two partition is used in every interval:
\[
q(x)
=
\begin{cases}
-1,
& x_0\leq0.5,\ x_1\leq0.5,\\
-\frac13,
& x_0\leq0.5,\ x_1>0.5,\\
+\frac13,
& x_0>0.5,\ x_2\leq0.5,\\
+1,
& x_0>0.5,\ x_2>0.5.
\end{cases}
\]
These scores remain fixed across all eight intervals. S2 uses the same
partition but changes the leaf effects across intervals:
\[
\begin{array}{c|rrrr}
k & L_1 & L_2 & L_3 & L_4 \\
\hline
1 & -1   & -1/3  &  1/3  &  1 \\
2 & -0.8 & -0.25 &  0.25 &  0.8 \\
3 & -0.5 & -0.15 &  0.15 &  0.5 \\
4 & -0.2 & -0.05 &  0.05 &  0.2 \\
5 &  0   &  0    &  0    &  0 \\
6 &  0.2 &  0.05 & -0.05 & -0.2 \\
7 &  0.5 &  0.15 & -0.15 & -0.5 \\
8 &  0.8 &  0.25 & -0.25 & -0.8 \\
\end{array}
\]
S3 uses the S1 partition during the first four intervals and a disjoint
partition during the last four, with root split \(x_3\leq0.5\), the
left branch split on \(x_4\leq0.5\), and the right branch split on
\(x_5\leq0.5\). The four leaf scores in both blocks are
\[
(-1,-1/3,+1/3,+1).
\]
Thus, the generating partition changes after the first four intervals,
while survival probabilities at later horizons also depend on hazards
accumulated during earlier intervals.

Censoring in S1--S3 is independent and exponentially distributed,
\[
C\sim\operatorname{Exp}(\rho_C).
\]
For each simulation scenario, signal level, and target censoring
probability \(q\in\{0.20,0.50\}\), the rate \(\rho_C\) is calibrated
separately by bisection to satisfy
\[
P(C<T)
=
1-E\left[\exp(-\rho_C T)\right]
=
q.
\]
Each scenario is crossed with \(n\in\{500,1000\}\), the two censoring
levels, and the two signal levels, yielding \(24\) design settings. We
generate \(50\) datasets per setting, for \(1{,}200\) simulated
datasets in total, and divide each dataset into \(60\%\) training,
\(20\%\) validation, and \(20\%\) testing. Because the true survival
probabilities are known, prediction is evaluated using integrated
squared error,
\[
\mathrm{ISE}
=
\frac{
    \sum_{i\in\mathcal I}
    \sum_{k=1}^K
    \alpha_k
    \left(
        \widehat S_i(\tau_k)
        -
        S_i^\star(\tau_k)
    \right)^2
}{
    |\mathcal I|
    \sum_{k=1}^K\alpha_k
}.
\]
Partition recovery is measured by pairwise agreement, which records
whether pairs of observations are grouped together or separated in the
same way by the fitted and generating partitions. For S1 and S2, the
reference is the common generating partition; for S3, the early or late
generating partition is used at the corresponding prediction horizons.

\begin{table}[h]
\centering
\small
\caption{
Simulation results by scenario. Each scenario contains 400 datasets
aggregated over sample size, censoring level, and signal strength.
Lower ISE and test IBS are better; higher partition agreement is
better.
}
\label{tab:appendix-simulation-methods}
\begin{tabular}{llrrrr}
\toprule
Scenario &
Model &
ISE &
Agreement &
Test IBS &
Violation rate \\
\midrule
S1
& Independent
& 0.010336 & 0.474829 & 0.199858 & 0.509749 \\
& Common unconstrained
& 0.008187 & 0.671474 & 0.197254 & 0.023706 \\
& Proposed
& 0.008186 & 0.671472 & 0.197260 & 0 \\

\addlinespace
S2
& Independent
& 0.003283 & 0.263300 & 0.209891 & 0.061439 \\
& Common unconstrained
& 0.003909 & 0.322658 & 0.210561 & 0.008644 \\
& Proposed
& 0.003919 & 0.323239 & 0.210564 & 0 \\

\addlinespace
S3
& Independent
& 0.011512 & 0.381374 & 0.207877 & 0.432239 \\
& Common unconstrained
& 0.011288 & 0.457139 & 0.207594 & 0.021016 \\
& Proposed
& 0.011285 & 0.457139 & 0.207592 & 0 \\
\bottomrule
\end{tabular}
\end{table}

\paragraph{Covariate-dependent censoring sensitivity.}

We also considered a sensitivity analysis with covariate-dependent
censoring satisfying \(T\perp C\mid X\). The analysis used the S1
event-time model with \(n=1000\) and the strong-signal setting
(\(\gamma=0.90\)); only the censoring mechanism and IPCW calculation
were changed. Conditional on \(X\), censoring was generated as
\[
C\mid X
\sim
\operatorname{Exp}\!\left\{
\lambda_{C0}
\exp\!\left[0.75(2X_0-1)\right]
\right\},
\]
where \(X_0\) was the only predictor of censoring and
\(\lambda_{C0}=0.155731\) was calibrated on an independent reference
sample of \(40{,}000\) observations to yield approximately \(50\%\)
censoring. For estimated conditional IPCW, the censoring survival
function was estimated using an exponential proportional hazards model,
\[
\widehat G(t\mid X)
=
\exp\!\left\{
-\widehat\lambda_{C0}
\exp\!\left[\widehat\beta(2X_0-1)\right]t
\right\},
\]
with \(\widehat\lambda_{C0}\) and \(\widehat\beta\) estimated by
maximum likelihood. The censoring model was fitted on the training
sample during model selection and refitted on the combined training
and validation sample for the final fit within each replicate. Oracle
conditional IPCW used the same survival model with the generating
values \(\lambda_{C0}=0.155731\) and \(\beta=0.75\).

\begin{table}[h]
\centering
\small
\caption{
Sensitivity analysis with covariate-dependent censoring. Entries are
mean integrated squared errors against the true survival function over
40 simulation replicates, with Monte Carlo standard errors in
parentheses.
}
\label{tab:conditional-censoring}
\begin{tabular}{lc}
\toprule
Censoring weights & ISE \\
\midrule
Marginal Kaplan--Meier & 0.007939 (0.000701) \\
Estimated conditional & 0.007085 (0.000589) \\
Oracle conditional    & 0.007436 (0.000640) \\
\bottomrule
\end{tabular}
\end{table}

Both conditional IPCW analyses had lower mean ISE than marginal
Kaplan--Meier weighting. This is consistent with the population analysis
in Section~\ref{sec:statistical-properties}: when censoring depends on
predictors, conditional censoring weights may be required to recover
the target survival probabilities.

\subsection{Freddie Mac mortgage termination application}
\label{app:mortgage-details}

The event is the first recorded zero-balance mortgage termination
within 60 months after first payment. Thirteen records whose recorded
termination precedes the defined first-payment time origin are
excluded, and mortgages that remain active through month 60 are
administratively censored at 60.5 months. The model uses credit score,
mortgage insurance percentage, original combined loan-to-value ratio,
original unpaid principal balance, original interest rate, original
loan term, number of borrowers, occupancy status, origination channel,
property type, loan purpose, and HARP indicator. Proposed uses maximum
depth two, minimum leaf size \(1{,}000\), and the regularization grid
\[
\{0,1,2,5,10,20,40\}.
\]

\begin{table}[t]
\centering
\small
{\color{black}
\caption{
Predictive context for the Freddie Mac mortgage termination
application. Entries are mean test IBS and standard error over five
prespecified splits. Lower values are better.
}
\label{tab:freddie-predictive-context}
\begin{tabular}{lc}
\toprule
Method & Test IBS \\
\midrule
Cox PH   & $0.1280 \pm 0.0004$ \\
RSF      & $0.1268 \pm 0.0004$ \\
SurTree  & $0.1295 \pm 0.0005$ \\
OSST     & $0.1309 \pm 0.0004$ \\
Proposed & $0.1295 \pm 0.0004$ \\
\bottomrule
\end{tabular}
}
\end{table}

UPB is selected as the root variable in every split, although the
threshold and subsequent splits vary across samples.

\begin{table}[t]
\centering
\small
\caption{
Selected splits across the five fitted Proposed trees in the Freddie
Mac application. UPB denotes original unpaid principal balance. The
lower-UPB and higher-UPB columns report the additional split within
each branch of the root.
}
\label{tab:appendix-freddie-structures}
\begin{tabular}{clll}
\toprule
Data split &
Root split &
Lower-UPB branch &
Higher-UPB branch \\
\midrule

1 &
UPB \(\leq \$393{,}500\) &
UPB \(\leq \$194{,}500\) &
rate \(\leq 3.7625\) \\

2 &
UPB \(\leq \$299{,}500\) &
None &
None \\

3 &
UPB \(\leq \$394{,}500\) &
UPB \(\leq \$237{,}500\) &
rate \(\leq 3.87\) \\

4 &
UPB \(\leq \$394{,}500\) &
UPB \(\leq \$237{,}500\) &
rate \(\leq 3.8575\) \\

5 &
UPB \(\leq \$313{,}500\) &
property type: SF vs.\ non-SF &
rate \(\leq 3.7845\) \\

\bottomrule
\end{tabular}
\end{table}

\begin{table}[H]
\centering
\scriptsize
\caption{
Cumulative mortgage termination probabilities (\%) for the four
leaves of the common tree in Figure~\ref{fig:freddie-seed1}. UPB
denotes original unpaid principal balance and rate denotes original
interest rate. Leaf populations refer to the final training plus
validation refit.
}
\label{tab:freddie-seed1-profiles}
\begin{tabular}{p{0.34\linewidth}rrrrrrr}
\toprule
Mortgage segment &
\(n\) &
6 mo. &
12 mo. &
24 mo. &
36 mo. &
48 mo. &
60 mo. \\
\midrule

UPB \(\leq \$194{,}500\)
& 21,763
& 1.14 & 3.44 & 8.66 & 15.39 & 23.39 & 31.60 \\

\(\$194{,}500 <\) UPB \(\leq \$393{,}500\)
& 15,000
& 2.19 & 6.59 & 11.97 & 19.17 & 27.96 & 36.73 \\

UPB \(> \$393{,}500\), rate \(\leq 3.7625\)
& 1,686
& 4.80 & 10.02 & 14.77 & 20.64 & 28.41 & 34.88 \\

UPB \(> \$393{,}500\), rate \(> 3.7625\)
& 1,540
& 7.34 & 19.81 & 27.08 & 36.10 & 44.29 & 54.42 \\

\bottomrule
\end{tabular}
\end{table}

\section{Proofs}
\label{app:proofs}

\subsection{Proof of Theorem~\ref{thm:optimal-leaf}}
\label{app:proof-optimal-leaf}

\begin{proof}
Using \(Z_{ik}^2=Z_{ik}\), the objective in
\eqref{eq:leaf-objective} can be written as
\[
\begin{aligned}
&\sum_{i\in B}
\sum_{k\in H}
\alpha_k w_{ik}(Z_{ik}-s_k)^2\\
&\qquad=
\sum_{k\in H}
\alpha_k
\left(
    R_{B,k}
    -2R_{B,k}s_k
    +W_{B,k}s_k^2
\right).
\end{aligned}
\]
For every \(k\) with \(W_{B,k}>0\),
\[
\begin{aligned}
&R_{B,k}
-2R_{B,k}s_k
+W_{B,k}s_k^2\\
&\qquad=
W_{B,k}
\left(
    s_k-\frac{R_{B,k}}{W_{B,k}}
\right)^2
+
R_{B,k}
-
\frac{R_{B,k}^2}{W_{B,k}}.
\end{aligned}
\]
The last two terms do not depend on \(s_k\), so minimizing
\eqref{eq:leaf-objective} over \(s\in\Mcone_H\) is equivalent to
minimizing
\[
\sum_{\substack{
    k\in H:\\
    W_{B,k}>0
}}
\alpha_kW_{B,k}
\left(
    s_k-\frac{R_{B,k}}{W_{B,k}}
\right)^2,
\]
which is \eqref{eq:isotonic-leaf-problem}. If \(W_{B,k}=0\), then
\(R_{B,k}=0\) because the observation weights are nonnegative, so that
coordinate contributes no loss. The resulting problem is weighted
isotonic regression.
\end{proof}

\subsection{Proof of Corollary~\ref{cor:leaf-cost}}
\label{app:proof-leaf-cost}

\begin{proof}
Weighted isotonic regression is constant on each final consecutive
block \(D\in\mathcal P_H(B)\). The fitted value on block \(D\) is
\[
    \overline s_D
    =
    \frac{
        \sum_{k\in D}\alpha_kR_{B,k}
    }{
        \sum_{k\in D}\alpha_kW_{B,k}
    }.
\]
Substituting this value into the contribution of block \(D\) to the
quadratic loss gives
\[
\begin{aligned}
&\sum_{k\in D}
\alpha_k
\left(
    R_{B,k}
    -2R_{B,k}\overline s_D
    +W_{B,k}\overline s_D^2
\right)\\
&\qquad=
\sum_{k\in D}\alpha_kR_{B,k}
-
\frac{
    \left(
        \sum_{k\in D}\alpha_kR_{B,k}
    \right)^2
}{
    \sum_{k\in D}\alpha_kW_{B,k}
}.
\end{aligned}
\]
Summing over the final blocks gives
\eqref{eq:minimum-leaf-loss}. Coordinates with zero total weight
contribute zero and are omitted from the second sum.
\end{proof}

\subsection{Proof of Theorem~\ref{thm:tree-recursion}}
\label{app:proof-tree-recursion}

\begin{proof}
A tree with no splits consists of a single leaf and therefore has loss
\(c_H(A)\). If this tree is feasible, then
\[
    G_{A,h,H}(0)=c_H(A).
\]
Otherwise, \(G_{A,h,H}(0)=+\infty\).
When \(h=0\), no split is allowed and
\[
    G_{A,0,H}(m)=+\infty,
    \qquad
    m\ge1.
\]
For \(h\ge1\) and \(m\ge1\), every feasible tree with \(m\) splits has
a root split \(b\in\Splits(A)\), a left subtree with \(m_L\) splits,
and a right subtree with \(m_R\) splits, where
\[
    m_L+m_R=m-1.
\]
Because the two child observation sets are disjoint and the tree loss
is additive over leaves, the minimum loss conditional on a fixed root
split and fixed \(m_L,m_R\) is
\[
    G_{A_b^-,h-1,H}(m_L)
    +
    G_{A_b^+,h-1,H}(m_R).
\]
Conversely, combining a valid root split with feasible left and right
subtrees gives a feasible tree for the parent problem. Minimizing over
the root split and all feasible allocations of the remaining splits
gives \eqref{eq:dp-recursion}.
\end{proof}

\subsection{Proof of Theorem~\ref{thm:population-one-time}}
\label{app:proof-population-one-time}

\begin{proof}
For the first term in \eqref{eq:population-loss},
\[
    \one\{\widetilde T>\tau_k\}
    =
    \one\{T>\tau_k,C>\tau_k\}.
\]
Under conditional independent censoring,
\[
\mathbb E
\left[
    \left.
    \frac{
        \one\{C>\tau_k\}
    }{
        G_{>}(\tau_k\mid X)
    }
    \right|
    T,X
\right]
=
1
\]
on \(\{T>\tau_k\}\). Therefore,
\[
\begin{aligned}
&\mathbb E
\left[
    \frac{
        \one\{\widetilde T>\tau_k\}
    }{
        G_{>}(\tau_k\mid X)
    }
    \left(
        1-s_k(X)
    \right)^2
    \,\middle|\,
    X
\right]\\
&\qquad=
\mathbb E
\left[
    \one\{T>\tau_k\}
    \left(
        1-s_k(X)
    \right)^2
    \,\middle|\,
    X
\right].
\end{aligned}
\]
Under the convention that the event is observed when \(T=C\),
\[
    \one\{\widetilde T\le\tau_k,\Delta=1\}
    =
    \one\{T\le\tau_k,C\ge T\}.
\]
Conditional independent censoring similarly gives
\[
\mathbb E
\left[
    \left.
    \frac{
        \one\{C\ge T\}
    }{
        G_{\ge}(T\mid X)
    }
    \right|
    T,X
\right]
=
1
\]
on \(\{T\le\tau_k\}\), and hence
\[
\begin{aligned}
&\mathbb E
\left[
    \frac{
        \one\{
            \widetilde T\le\tau_k,
            \Delta=1
        \}
    }{
        G_{\ge}(\widetilde T\mid X)
    }
    s_k(X)^2
    \,\middle|\,
    X
\right]\\
&\qquad=
\mathbb E
\left[
    \one\{T\le\tau_k\}
    s_k(X)^2
    \,\middle|\,
    X
\right].
\end{aligned}
\]
Combining the two terms yields
\[
    \mathbb E[\ell_k(s_k)\mid X]
    =
    \mathbb E
    \left[
        \left(
            \one\{T>\tau_k\}-s_k(X)
        \right)^2
        \,\middle|\,
        X
    \right],
\]
which proves \eqref{eq:population-identity}. Let
\[
    S_k(X)
    =
    \mathbb P(T>\tau_k\mid X).
\]
The conditional risk can then be written as
\[
\begin{aligned}
&S_k(X)
\left(
    1-s_k(X)
\right)^2
+
\left(
    1-S_k(X)
\right)
s_k(X)^2\\
&\qquad=
S_k(X)
\left(
    1-S_k(X)
\right)
+
\left(
    s_k(X)-S_k(X)
\right)^2.
\end{aligned}
\]
This gives \eqref{eq:population-risk-decomposition}. The second term is
uniquely minimized at
\[
    s_k(X)=S_k(X),
\]
which proves \eqref{eq:population-target}.
\end{proof}

\subsection{Proof of Corollary~\ref{cor:population-partition}}
\label{app:proof-population-partition}

\begin{proof}
Fix a partition cell \(B_j\) with
\[
    \mathbb P(X\in B_j)>0.
\]
At prediction time \(\tau_k\), restrict the prediction to be a constant
\(s_{B_j,k}\) for all \(X\in B_j\). By
Theorem~\ref{thm:population-one-time}, the part of the population risk
that depends on \(s_{B_j,k}\) is minimized by
\[
\begin{aligned}
s_{B_j,k}^\star
&=
\mathbb E
\left[
    S_k(X)
    \,\middle|\,
    X\in B_j
\right]\\
&=
\mathbb P(T>\tau_k\mid X\in B_j).
\end{aligned}
\]
These conditional survival probabilities are nonincreasing in \(k\),
so the unrestricted population minimizer in each partition cell already
satisfies the monotonicity constraint. Imposing monotonicity therefore
does not change the minimum population risk for the fixed partition.
The same argument applies to every partition in the same tree class,
so minimizing over that class with or without the monotonicity
constraint gives the same minimum population risk.
\end{proof}

\clearpage
\lhead{Learning One Decision Tree Across Survival Prediction Horizons}
\section{GPU implementation}
\label{app:gpu}

We use two levels of parallelism on the GPU~\citep{lucas2026gpu}.
Across blocks, we evaluate different combinations of root splits and
predictors. Within each block, threads compare thresholds for the same
predictor using shared cumulative sums.

\subsection{How the GPU evaluates candidate splits}

\paragraph{Reusing sums across thresholds.}
At maximum depth two, splitting a child of the root produces two leaves.
To evaluate each candidate threshold, the GPU needs the loss in both
leaves. It can compute these losses without scanning the observations
again for every threshold.
We sort observations once per predictor. For each child, the GPU follows
this order to accumulate counts and sums of \(w_{ik}\), \(w_{ik}Z_{ik}\),
and \(w_{ik}Z_{ik}^2\) at each horizon \(k\). At any threshold, the cumulative
sums give the totals for one leaf. Subtracting them from the child totals
gives the corresponding sums for the other leaf.

\begin{figure}[H]
\centering
\includegraphics[width=\linewidth]{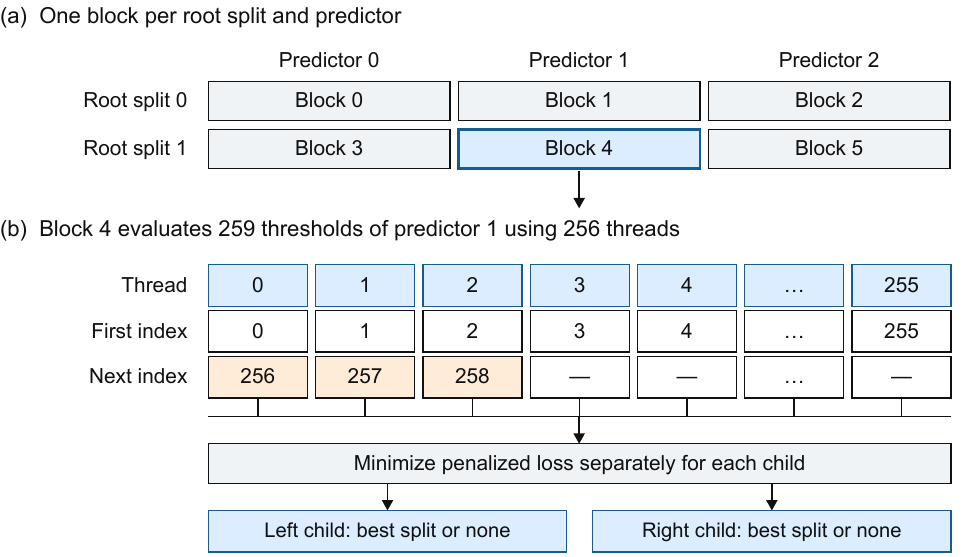}
\small
\caption{Threshold evaluation for two root splits and three predictors.
Indices start at zero. Block~4 tests predictor~1 for both children of
root split~1. Thread \(j\) checks positions \(j,j+256,\ldots\) in the
threshold list. With 259 thresholds, only threads 0, 1, and 2 check a
second threshold.}
\label{fig:gpu-allocation}
\end{figure}

\paragraph{Dividing the work.}
CUDA groups threads into blocks. For \(r\) root splits and \(p\) predictors,
\(2rp\) blocks of 32 threads compute the sums, one per root split, predictor,
and child. Then \(rp\) blocks of 256 threads each test one predictor for
both children of one root split (Figure~\ref{fig:gpu-allocation}).

\setlength{\intextsep}{7pt}

\paragraph{Choosing a split.}
For each feasible split, a thread fits the two leaf profiles by weighted
isotonic regression~\eqref{eq:isotonic-leaf-problem}. For each child, the block
returns the feasible threshold with the lowest loss, if one exists.
Ties favor the earlier threshold. The CPU compares the best splits across
predictors and splits the child only if the reduction in loss exceeds \(\lambda\).

We use the same GPU search to fit trees of maximum depth three.
For each candidate root split, we independently fit a subtree of depth
at most two on each side. The penalized loss in~\eqref{eq:penalized-tree-problem}
is the sum of the two subtree losses, including their split penalties,
plus \(\lambda\) for the root split.

\clearpage
\subsection{CPU and GPU optimization times}
\begin{figure}[H]
\centering
\includegraphics[width=\linewidth]{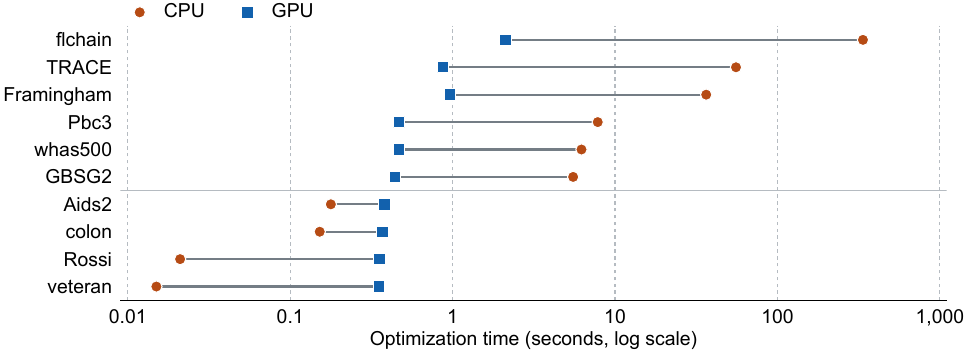}
\small
\caption{Optimization time for the common-partition tree. Each line joins
the CPU and GPU times for one dataset. The GPU was faster on the six
datasets above the divider and the CPU on the four below it.}
\label{fig:cpu-gpu}
\end{figure}

Figure~\ref{fig:cpu-gpu} compares optimization times on the ten datasets
in Table~\ref{tab:benchmark-datasets}. On flchain, optimization took
336.3 seconds on the CPU and 2.1 seconds on the GPU, a speedup of about
\(159\times\). On the four datasets where the CPU was faster, its optimization
time was below 0.2 seconds.

Sample size alone does not determine which implementation is faster
(Table~\ref{tab:gpu-times}). On TRACE (1,878 observations), the GPU was
about 64 times faster than the CPU. On Aids2 (2,839 observations), the
CPU took less than half the GPU time. The number of thresholds to check
also depends on how many distinct values each predictor takes.

\begin{table}[H]
\centering
\small
\caption{Optimization times on an Intel Xeon CPU (2.20 GHz, 12 logical CPUs)
and an NVIDIA A100-SXM4 GPU (80 GB). A CPU/GPU time ratio above one favors the GPU.}
\label{tab:gpu-times}
\vspace{3pt}
\renewcommand{\arraystretch}{1.22}
\begin{tabular}{@{}l*{4}{c}@{}}
\toprule
Dataset & \makebox[68pt]{Observations} & \makebox[68pt]{CPU (s)} & \makebox[68pt]{GPU (s)} & \makebox[68pt]{CPU/GPU} \\
\midrule
flchain & 7,874 & 336.313 & 2.116 & 158.96 \\
TRACE & 1,878 & 55.58 & 0.87 & 64.03 \\
Framingham & 4,699 & 36.434 & 0.965 & 37.77 \\
Pbc3 & 349 & 7.827 & 0.467 & 16.75 \\
whas500 & 461 & 6.216 & 0.466 & 13.33 \\
GBSG2 & 686 & 5.522 & 0.440 & 12.54 \\
Aids2 & 2,839 & 0.178 & 0.381 & 0.47 \\
colon & 929 & 0.152 & 0.371 & 0.41 \\
Rossi & 432 & 0.021 & 0.355 & 0.06 \\
veteran & 137 & 0.015 & 0.353 & 0.04 \\
\bottomrule
\end{tabular}
\end{table}


\clearpage
\begin{thebibliography}{26}
\providecommand{\natexlab}[1]{#1}
\providecommand{\url}[1]{\texttt{#1}}
\expandafter\ifx\csname urlstyle\endcsname\relax
  \providecommand{\doi}[1]{doi: #1}\else
  \providecommand{\doi}{doi: \begingroup \urlstyle{rm}\Url}\fi

\bibitem[Barlow et~al.(1972)Barlow, Bartholomew, Bremner, and
  Brunk]{barlow1972}
Richard~E. Barlow, David~J. Bartholomew, J.~M. Bremner, and Hugh~D. Brunk.
\newblock \emph{Statistical Inference under Order Restrictions: The Theory and
  Application of Isotonic Regression}.
\newblock John Wiley \& Sons, 1972.

\bibitem[Bertsimas et~al.(2022)Bertsimas, Dunn, Gibson, and
  Orfanoudaki]{bertsimas2022optimal}
Dimitris Bertsimas, Jack Dunn, Emma Gibson, and Agni Orfanoudaki.
\newblock Optimal survival trees.
\newblock \emph{Machine Learning}, 111\penalty0 (8):\penalty0 2951--3023, 2022.
\newblock \doi{10.1007/s10994-021-06117-0}.

\bibitem[De'ath(2002)]{death2002multivariate}
Glenn De'ath.
\newblock Multivariate regression trees: A new technique for modeling
  species--environment relationships.
\newblock \emph{Ecology}, 83\penalty0 (4):\penalty0 1105--1117, 2002.
\newblock \doi{10.1890/0012-9658(2002)083[1105:MRTANT]2.0.CO;2}.

\bibitem[Dispenzieri et~al.(2012)Dispenzieri, Katzmann, Kyle, Larson, Therneau,
  Colby, Clark, Mead, Kumar, Melton, and Rajkumar]{dispenzieri2012free}
Angela Dispenzieri, Jerry~A. Katzmann, Robert~A. Kyle, Dirk~R. Larson, Terry~M.
  Therneau, Colin~L. Colby, Raynell~J. Clark, Graham~P. Mead, Shaji Kumar,
  L.~Joseph Melton, III, and S.~Vincent Rajkumar.
\newblock Use of nonclonal serum immunoglobulin free light chains to predict
  overall survival in the general population.
\newblock \emph{Mayo Clinic Proceedings}, 87\penalty0 (6):\penalty0 517--523,
  2012.
\newblock \doi{10.1016/j.mayocp.2012.03.009}.

\bibitem[Drysdale(2022)]{drysdale2022survset}
Erik Drysdale.
\newblock {SurvSet}: An open-source time-to-event dataset repository.
\newblock \emph{arXiv preprint arXiv:2203.03094}, 2022.

\bibitem[Gerds \& Schumacher(2006)Gerds and Schumacher]{gerds2006}
Thomas~A. Gerds and Martin Schumacher.
\newblock Consistent estimation of the expected {Brier} score in general
  survival models with right-censored event times.
\newblock \emph{Biometrical Journal}, 48\penalty0 (6):\penalty0 1029--1040,
  2006.
\newblock \doi{10.1002/bimj.200610301}.

\bibitem[Gordon \& Olshen(1985)Gordon and Olshen]{gordon1985tree}
Louis Gordon and Richard~A. Olshen.
\newblock Tree-structured survival analysis.
\newblock \emph{Cancer Treatment Reports}, 69\penalty0 (10):\penalty0
  1065--1069, 1985.

\bibitem[Graf et~al.(1999)Graf, Schmoor, Sauerbrei, and
  Schumacher]{graf1999assessment}
Erika Graf, Claudia Schmoor, Willi Sauerbrei, and Martin Schumacher.
\newblock Assessment and comparison of prognostic classification schemes for
  survival data.
\newblock \emph{Statistics in Medicine}, 18\penalty0 (17--18):\penalty0
  2529--2545, 1999.
\newblock
  \doi{10.1002/(SICI)1097-0258(19990915/30)18:17/18<2529::AID-SIM274>3.0.CO;2-5}.

\bibitem[Hosmer et~al.(2008)Hosmer, Lemeshow, and May]{hosmer2008applied}
David~W. Hosmer, Stanley Lemeshow, and Susanne May.
\newblock \emph{Applied Survival Analysis: Regression Modeling of Time-to-Event
  Data}.
\newblock Wiley, 2nd edition, 2008.
\newblock \doi{10.1002/9780470258019}.

\bibitem[Huisman et~al.(2024)Huisman, van~der Linden, and
  Demirovi{\'c}]{huisman2024optimal}
Tim Huisman, Jacobus G.~M. van~der Linden, and Emir Demirovi{\'c}.
\newblock Optimal survival trees: A dynamic programming approach.
\newblock \emph{Proceedings of the AAAI Conference on Artificial Intelligence},
  38\penalty0 (11):\penalty0 12680--12688, 2024.
\newblock \doi{10.1609/aaai.v38i11.29163}.

\bibitem[Jensen et~al.(1997)Jensen, Torp-Pedersen, Hildebrandt, K{\o}ber,
  Nielsen, Melchior, Joen, and Andersen]{jensen1997trace}
G.~V.~H. Jensen, C.~Torp-Pedersen, P.~Hildebrandt, L.~K{\o}ber, F.~E. Nielsen,
  T.~Melchior, T.~Joen, and P.~K. Andersen.
\newblock Does in-hospital ventricular fibrillation affect prognosis after
  myocardial infarction?
\newblock \emph{European Heart Journal}, 18\penalty0 (6):\penalty0 919--924,
  1997.
\newblock \doi{10.1093/oxfordjournals.eurheartj.a015379}.

\bibitem[Kocev et~al.(2009)Kocev, D{\v{z}}eroski, White, Newell, and
  Griffioen]{kocev2009multitarget}
Dragi Kocev, Sa{\v{s}}o D{\v{z}}eroski, Matt~D. White, Graeme~R. Newell, and
  Peter Griffioen.
\newblock Using single- and multi-target regression trees and ensembles to
  model a compound index of vegetation condition.
\newblock \emph{Ecological Modelling}, 220\penalty0 (8):\penalty0 1159--1168,
  2009.
\newblock \doi{10.1016/j.ecolmodel.2009.01.037}.

\bibitem[Lombard et~al.(1993)Lombard, Portmann, Neuberger, Williams, Tygstrup,
  Ranek, Ring-Larsen, Rod{\'e}s, Navasa, Tr{\'e}po, Pape, Schou, Badsberg, and
  Andersen]{lombard1993cyclosporin}
Martin Lombard, Bernard Portmann, James Neuberger, Roger Williams, Niels
  Tygstrup, Leo Ranek, Helmer Ring-Larsen, Juan Rod{\'e}s, Miguel Navasa,
  Christian Tr{\'e}po, Gerd~R. Pape, Geert Schou, Jens~Henrik Badsberg, and
  Per~Kragh Andersen.
\newblock Cyclosporin {A} treatment in primary biliary cirrhosis: Results of a
  long-term placebo controlled trial.
\newblock \emph{Gastroenterology}, 104\penalty0 (2):\penalty0 519--526, 1993.
\newblock \doi{10.1016/0016-5085(93)90422-9}.

\bibitem[Lucas et~al.(2026)Lucas, Meng, and Mazumder]{lucas2026gpu}
Ryan Lucas, Xiang Meng, and Rahul Mazumder.
\newblock A GPU-accelerated nonlinear branch-and-bound framework for sparse
  linear models.
\newblock \emph{arXiv preprint arXiv:2602.04551}, 2026.
\newblock URL \url{https://arxiv.org/abs/2602.04551}.

\bibitem[Mahmood et~al.(2014)Mahmood, Levy, Vasan, and
  Wang]{mahmood2014framingham}
Syed~S. Mahmood, Daniel Levy, Ramachandran~S. Vasan, and Thomas~J. Wang.
\newblock The {Framingham Heart Study} and the epidemiology of cardiovascular
  disease: A historical perspective.
\newblock \emph{The Lancet}, 383\penalty0 (9921):\penalty0 999--1008, 2014.
\newblock \doi{10.1016/S0140-6736(13)61752-3}.

\bibitem[Moertel et~al.(1990)Moertel, Fleming, Macdonald, Haller, Laurie,
  Goodman, Ungerleider, Emerson, Tormey, Glick, Veeder, and
  Mailliard]{moertel1990levamisole}
Charles~G. Moertel, Thomas~R. Fleming, John~S. Macdonald, Daniel~G. Haller,
  John~A. Laurie, Phyllis~J. Goodman, James~S. Ungerleider, William~A. Emerson,
  Douglas~C. Tormey, John~H. Glick, Michael~H. Veeder, and James~A. Mailliard.
\newblock Levamisole and fluorouracil for adjuvant therapy of resected colon
  carcinoma.
\newblock \emph{New England Journal of Medicine}, 322\penalty0 (6):\penalty0
  352--358, 1990.
\newblock \doi{10.1056/NEJM199002083220602}.

\bibitem[Molinaro et~al.(2004)Molinaro, Dudoit, and van~der
  Laan]{molinaro2004tree}
Annette~M. Molinaro, Sandrine Dudoit, and Mark~J. van~der Laan.
\newblock Tree-based multivariate regression and density estimation with
  right-censored data.
\newblock \emph{Journal of Multivariate Analysis}, 90\penalty0 (1):\penalty0
  154--177, 2004.
\newblock \doi{10.1016/j.jmva.2004.02.003}.

\bibitem[Prentice(1973)]{prentice1973exponential}
Ross~L. Prentice.
\newblock Exponential survivals with censoring and explanatory variables.
\newblock \emph{Biometrika}, 60\penalty0 (2):\penalty0 279--288, 1973.
\newblock \doi{10.1093/biomet/60.2.279}.

\bibitem[Rindt et~al.(2022)Rindt, Hu, Steinsaltz, and Sejdinovic]{rindt2022}
David Rindt, Robert Hu, David Steinsaltz, and Dino Sejdinovic.
\newblock Survival regression with proper scoring rules and monotonic neural
  networks.
\newblock In \emph{Proceedings of the 25th International Conference on
  Artificial Intelligence and Statistics}, volume 151 of \emph{Proceedings of
  Machine Learning Research}, pp.\  1190--1205. PMLR, 2022.

\bibitem[Ripley \& Solomon(1994)Ripley and Solomon]{ripley1994aids}
Brian~D. Ripley and P.~J. Solomon.
\newblock A note on {Australian} {AIDS} survival.
\newblock Technical Report 94/3, Department of Statistics, University of
  Adelaide, 1994.

\bibitem[Robertson et~al.(1988)Robertson, Wright, and Dykstra]{robertson1988}
Tim Robertson, F.~T. Wright, and Richard~L. Dykstra.
\newblock \emph{Order Restricted Statistical Inference}.
\newblock John Wiley \& Sons, 1988.

\bibitem[Rossi et~al.(1980)Rossi, Berk, and Lenihan]{rossi1980money}
Peter~H. Rossi, Richard~A. Berk, and Kenneth~J. Lenihan.
\newblock \emph{Money, Work, and Crime: Experimental Evidence}.
\newblock Academic Press, 1980.

\bibitem[Roy et~al.(2022)Roy, Stepi{\v{s}}nik, {Pooled Resource Open-Access ALS
  Clinical Trials Consortium}, Vens, and D{\v{z}}eroski]{roy2022survival}
Bijit Roy, Toma{\v{z}} Stepi{\v{s}}nik, {Pooled Resource Open-Access ALS
  Clinical Trials Consortium}, Celine Vens, and Sa{\v{s}}o D{\v{z}}eroski.
\newblock Survival analysis with semi-supervised predictive clustering trees.
\newblock \emph{Computers in Biology and Medicine}, 141:\penalty0 105001, 2022.
\newblock \doi{10.1016/j.compbiomed.2021.105001}.

\bibitem[Schumacher et~al.(1994)Schumacher, Bastert, Bojar, H{\"u}bner,
  Olschewski, Sauerbrei, Schmoor, Beyerle, Neumann, and
  Rauschecker]{schumacher1994randomized}
Martin Schumacher, Gunter Bastert, Hans Bojar, Klaus H{\"u}bner, Manfred
  Olschewski, Willi Sauerbrei, Claudia Schmoor, C.~Beyerle, R.~L. Neumann, and
  H.~F. Rauschecker.
\newblock Randomized 2 x 2 trial evaluating hormonal treatment and the duration
  of chemotherapy in node-positive breast cancer patients. {German Breast
  Cancer Study Group}.
\newblock \emph{Journal of Clinical Oncology}, 12\penalty0 (10):\penalty0
  2086--2093, 1994.
\newblock \doi{10.1200/JCO.1994.12.10.2086}.

\bibitem[Segal(1988)]{segal1988regression}
Mark~R. Segal.
\newblock Regression trees for censored data.
\newblock \emph{Biometrics}, 44\penalty0 (1):\penalty0 35--47, 1988.
\newblock \doi{10.2307/2531894}.

\bibitem[Zhang et~al.(2024)Zhang, Xin, Seltzer, and Rudin]{zhang2024optimal}
Rui Zhang, Rui Xin, Margo Seltzer, and Cynthia Rudin.
\newblock Optimal sparse survival trees.
\newblock In \emph{Proceedings of the 27th International Conference on
  Artificial Intelligence and Statistics}, volume 238 of \emph{Proceedings of
  Machine Learning Research}, pp.\  352--360. PMLR, 2024.

\end{thebibliography}
\end{document}